\documentclass[conference]{IEEEtran}
\usepackage{times}
\usepackage[numbers,sort&compress]{natbib}
\usepackage{amsmath,amssymb}
\usepackage{booktabs,graphicx}
\usepackage{multirow}
\usepackage{array}
\usepackage{xspace}
\usepackage[table]{xcolor}
\definecolor{vtatable}{RGB}{237,244,250}
\usepackage{xurl}
\usepackage[hidelinks,bookmarks=true]{hyperref}
\usepackage[noabbrev,nameinlink]{cleveref}
\crefname{paragraph}{section}{sections}
\Crefname{paragraph}{Section}{Sections}
\crefname{appendixsection}{Appendix}{Appendices}
\Crefname{appendixsection}{Appendix}{Appendices}

\renewcommand{\dbltopfraction}{0.70}

\newcommand{\fitwidth}[1]{\begingroup\sbox0{#1}\ifdim\wd0>\linewidth\resizebox{\linewidth}{!}{\usebox0}\else\usebox0\fi\endgroup}

\definecolor{draftamber}{RGB}{155,92,20}

\newcommand{\papertitle}{Visual Thought Action Model}
\newcommand{\papersubtitle}{Grounding Video Foundation Models for Generalizable Robot Manipulation}
\title{\papertitle\\[3pt]{\large\papersubtitle}}

\newcommand{\authormarks}[1]{\textsuperscript{#1}}
\author{
  \IEEEauthorblockN{%
    \parbox[t]{\textwidth}{\centering\normalsize
      \mbox{Juncheng~Mu\authormarks{1,2,*}},
      \mbox{Chengyu~Bai\authormarks{3,*}},
      \mbox{Longfei~Li\authormarks{1}},
      \mbox{Chenxiao~Zhang\authormarks{1}},
      \mbox{Youliang~Zhang\authormarks{1,2}},
      \mbox{Shaoting~Qiao\authormarks{1}},
      \mbox{Heyuan~Yao\authormarks{1,3}},
      \mbox{Hao~Luo\authormarks{1,3}},
      \mbox{Yucheng~Wang\authormarks{1}},
      \mbox{Zhilong~Zhang\authormarks{1}},
      \mbox{Guanghao~Li\authormarks{1}},
      \mbox{Shanghang~Zhang\authormarks{3,\textdagger}},
      \mbox{Boyi~Li\authormarks{4,\textdagger}},
      \mbox{Huazhe~Xu\authormarks{2,\textdagger}},
      \mbox{Qian~Wang\authormarks{1,\textdagger}}
    }%
  }
  \IEEEauthorblockA{%
    \parbox[t]{0.96\textwidth}{\centering
      \mbox{\authormarks{1}ByteDance Seed}\hspace{1em}%
      \mbox{\authormarks{2}Tsinghua University}\hspace{1em}%
      \mbox{\authormarks{3}Peking University}\hspace{1em}%
      \mbox{\authormarks{4}The Chinese University of Hong Kong}\endgraf
      \textcolor[HTML]{68747C}{%
        \mbox{\authormarks{*}Equal contribution}\hspace{1em}%
        \mbox{\authormarks{\textdagger}Corresponding authors}}\endgraf
      Project page: \textcolor[HTML]{246C68}{\url{https://visual-thought-action-model.github.io/}}
    }%
  }
}

\hypersetup{
    pdftitle={Visual Thought Action Model: Grounding Video Foundation Models for Generalizable Robot Manipulation},
    pdfauthor={Juncheng Mu, Chengyu Bai, Longfei Li, Chenxiao Zhang, Youliang Zhang, Shaoting Qiao, Heyuan Yao, Hao Luo, Yucheng Wang, Zhilong Zhang, Guanghao Li, Shanghang Zhang, Boyi Li, Huazhe Xu, Qian Wang},
    pdfsubject={Transferring video foundation model priors to generalizable robot manipulation}
}

\begin{document}
\maketitle
\begin{abstract}
Powerful general-purpose video foundation models offer a promising source of transferable manipulation knowledge beyond costly robot demonstrations. Yet \emph{visual instruction following does not directly translate into effective closed-loop robot control}.
We introduce Visual Thought Action (VTA), an agentic framework that grounds pretrained video priors in robot manipulation through \emph{visual thought}, a dense spatiotemporal representation capturing both what to accomplish and how to accomplish it. VTA organizes manipulation into agent-defined semantic subtasks, each imagined as a coherent visual event, preserving the native joint generation paradigm of pretrained video models. An inverse dynamics model compiles each visual plan into compact, action-grounded memory, which a vision-language-action expert reuses for high-frequency feedback control. This design decouples the semantic horizon of visual planning from the frequency of physical execution.
With only $\sim$20 hours of target-embodiment adaptation data, the MiniMax H3 video expert achieves 88.13\% visual instruction following on RoboDojo-Open. VTA achieves 83.8\% success on RoboTwin Clean2Random and 81\% across five unseen real-world tasks without task-specific fine-tuning. Compared with GPT-6 Astra direct control, VTA achieves comparable success (81\% vs.\ 84\%) with a $\sim$36$\times$ speedup, reducing average task completion time from $\sim$15 minutes to 25 seconds.
Beyond execution, visual thought serves as a reusable interface for multimodal in-context learning, dense reward guidance, and synthetic demonstration generation. These results suggest that broad manipulation knowledge can be acquired through large-scale video pretraining and grounded in efficient robot control with limited embodiment-specific data.
\end{abstract}

\begin{figure*}[t]
    \centering
    \includegraphics[width=\linewidth,trim=0 1.2bp 0 1bp,clip]{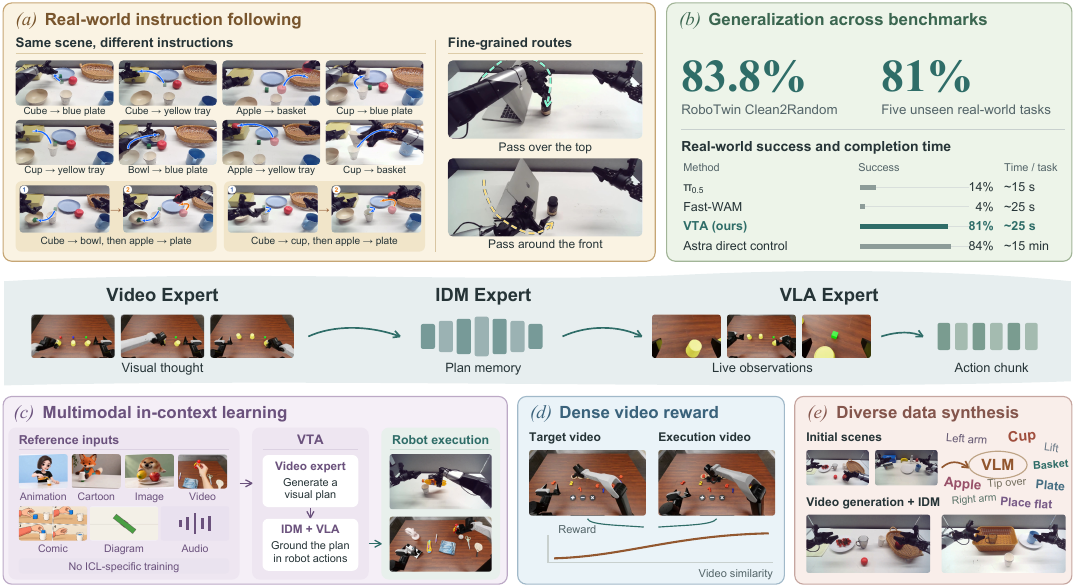}
    \caption{
    \textbf{Visual Thought links video planning, feedback control, and robot learning.}
    The video expert generates a visual plan, the IDM expert compiles it into action-grounded plan memory, and the VLA expert uses that memory and live observations to predict action chunks.
    \textbf{(a)} A robot follows different instructions in the same scene and takes distinct routes over or around an obstacle.
    \textbf{(b)} Task success on RoboTwin Clean2Random and five held-out real-robot tasks, along with a real-world comparison of success and completion time.
    \textbf{(c)} Image, video, and audio references can specify behavior without training specific to in-context learning.
    \textbf{(d)} Visual thought can provide dense video-similarity rewards for refinement learning.
    \textbf{(e)} A VLM proposes instructions, and the video expert and IDM generate action-labeled demonstrations for downstream policy training.
    }
    \label{fig:teaser}
\end{figure*}

\section{Introduction}
\label{sec:introduction}

Generalizable robot manipulation requires understanding and executing diverse, fine-grained instructions specifying objects, arm selection, grasps, motion trajectories, and placement configurations. Recent vision-language-action (VLA) models leverage semantic knowledge from pretrained vision-language models, while world-action models (WAMs) inherit interaction priors from video generation models \citep{brohan2023rt2,black2024pi0,ye2026dreamzero,li2026lingbot}. Expanding the repertoire of these models, however, remains heavily reliant on embodiment-specific training data. Large-scale robot demonstrations \citep{black2024pi0,black2025pi05,liu2024rdt}, portable data collection interfaces \citep{chi2024universal,xu2025dexumi,cheng2026tacumi}, and human-centric demonstrations \citep{kareer2024egomimic,zheng2026egoscale} have broadened the available supervision, but acquiring diverse manipulation skills still requires extensive data collection, curation, and alignment across heterogeneous embodiments and action spaces. This motivates a fundamental question: \textbf{Can robots acquire generalizable behavioral knowledge without learning every manipulation skill from embodiment-specific demonstrations?}

We initially investigate this question by expanding embodied pretraining. Despite continued pretraining on $\sim$70,000 hours of heterogeneous embodied data, BAGEL \citep{deng2025bagel} achieves only 5.38\% visual instruction following on RoboDojo-Open \citep{chen2026robodojo} after target-embodiment adaptation. In contrast, MiniMax H3, a general-purpose video foundation model \citep{minimax2026h3}, achieves 88.13\% with the same $\sim$20 hours of target-embodiment data and no additional embodied pretraining (\Cref{fig:backbone_transfer}). While differences in architecture, scale, and pretraining preclude a controlled comparison of pretraining strategies, this observation motivates an alternative direction: \textbf{grounding the behavioral knowledge of general-purpose video foundation models in robot manipulation}. Large-scale video pretraining captures how tasks unfold through motion, interaction, and object transformations without requiring embodiment-specific action annotations. This suggests a promising division of learning: acquiring broad interaction priors from general-purpose videos and using limited robot-specific data to ground them in physical actions. Yet \textbf{visual instruction following does not directly translate into effective closed-loop robot control}. Physical manipulation demands precise and frequent action updates in response to evolving observations, motivating an architecture that retains pretrained knowledge while decoupling video generation from the frequency of robot control.

To bridge this gap, we introduce \emph{visual thought}, a dense spatiotemporal representation that captures \textbf{both what to accomplish and how to accomplish it}. Building on video planning and intermediate visual reasoning \citep{du2023unipi,huang2025thinkact,ma2025vita}, visual thought encodes an intended manipulation strategy over a complete semantic subtask, including arm selection, grasp strategy, motion, and placement orientation. Crucially, semantic subtasks provide natural units for instruction-conditioned video generation. Imagining each interaction as a coherent visual event retains the pretrained model's native joint, bidirectional denoising process without imposing artificial fixed-length windows. This allows interdependent manipulation phases, from approach and grasp to transport and placement, to be modeled jointly within a coherent visual plan.

\begin{figure*}[t]
    \centering
    \includegraphics[width=\linewidth,trim=0 9.9bp 0 2.9bp,clip]{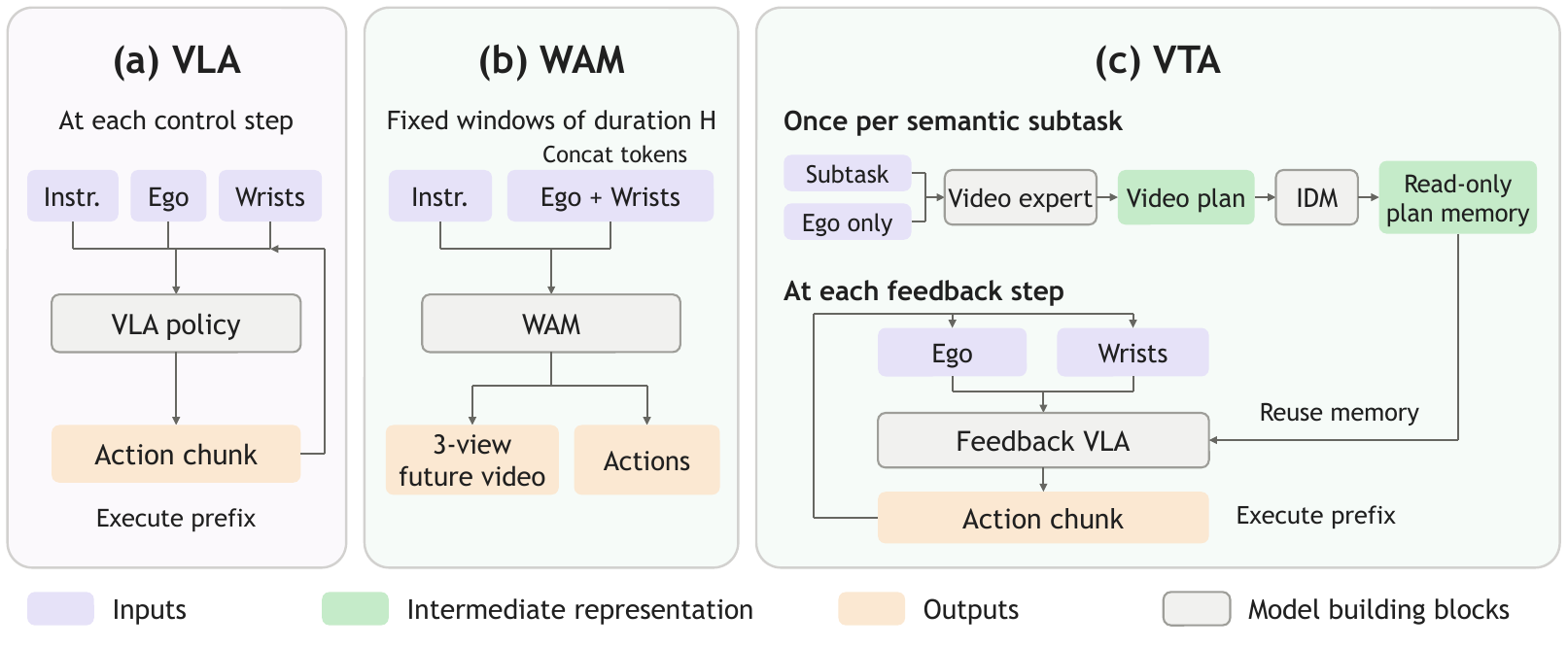}
    \caption{
    \textbf{Planning units and visual conditioning in VLA, WAM, and VTA.}
\textbf{VLA} predicts action chunks conditioned on the instruction and current observations at each control step.
\textbf{WAM} concatenates ego and wrist observation tokens to predict three-view future video and actions over fixed temporal windows of duration $H$.
\textbf{VTA} generates a video plan for each agent-defined semantic subtask, conditioned on the ego view and subtask instruction.
The IDM compiles each plan once into read-only memory, which the feedback VLA reuses alongside updated ego and wrist observations.
    }
    \label{fig:paradigm}
\end{figure*}

We propose \textbf{VTA}, an agentic framework that grounds event-complete visual thought in robot actions through action-grounded plan memory (\Cref{fig:paradigm}). An agentic planner decomposes complex instructions into semantic subtasks and invokes a video expert to imagine each subtask as a complete visual event. An inverse dynamics model (IDM) then compiles the dense video representation into compact, layer-wise plan memory, substantially reducing the computational cost of repeated feedback inference. Rather than directly executing the decoded actions, VTA jointly trains the IDM and VLA expert with inverse-dynamics reconstruction and feedback action prediction objectives, encouraging the memory to retain information essential for execution. Conditioned on this persistent memory and live observations, the VLA expert generates high-frequency control actions. This architecture decouples the semantic scope of visual planning from the temporal resolution of physical control, enabling general-purpose video priors to guide efficient, embodiment-specific execution.

We evaluate VTA across simulation and real-world manipulation tasks to assess its generalization and execution efficiency. VTA achieves 83.8\% success on RoboTwin Clean2Random \citep{chen2025robotwin} and an average success rate of 81\% across five challenging, unseen real-world tasks without task-specific fine-tuning. Notably, VTA achieves comparable success to Astra direct control (81\% vs.\ 84\%) while reducing the average task completion time from approximately 15 minutes to 25 seconds, a $\sim$36$\times$ speedup. These results highlight the potential of general-purpose video priors to support diverse manipulation tasks without compromising execution efficiency.

Beyond direct execution, visual thought provides a reusable interface for behavior specification and policy learning. By inheriting the video foundation model's multimodal conditioning capabilities, VTA supports in-context behavior specification through image, video, and audio references without ICL-specific training, complementing demonstration-conditioned robot policies \citep{fu2025icrt,vosylius2025instant,shah2026mimicdroid,zhou2026zerowam}. For policy learning, the imagined interactions can provide dense video-based reward guidance for reinforcement learning \citep{escontrela2023viper} or be paired with IDM-decoded actions to synthesize demonstrations for offline training \citep{jang2025dreamgen,ye2024lapa}.

Our contributions are threefold:
\begin{itemize}
    \item \textbf{General-purpose video models as a source of transferable manipulation knowledge.} We demonstrate that the rich knowledge from a powerful general-purpose video foundation model can be grounded in diverse robot manipulation tasks with limited embodiment-specific data, suggesting an alternative to large-scale robot-action pretraining.

    \item \textbf{VTA: decoupling visual planning from robot execution.} We introduce an agentic framework that imagines complete semantic subtasks as coherent visual events and compiles them into compact, action-grounded plan memory through joint inverse-dynamics and feedback action learning. This design preserves the pretrained model's event-level generation capabilities while enabling efficient, high-frequency closed-loop control.

    \item \textbf{Visual thought as a reusable interface for behavior specification and policy learning.} We demonstrate that visual thought enables multimodal in-context behavior specification without specific training, dense video-based reward guidance for reinforcement learning, and automated synthesis of action-labeled demonstrations for training standalone robot policies.
\end{itemize}%
\section{Related Work}
\label{sec:related_work}

\paragraph{Foundation-model priors for robot manipulation}
Generalizable robot manipulation has benefited from both scaling embodied data and transferring knowledge from pretrained foundation models. Large-scale multi-robot datasets and generalist policies broaden coverage across tasks, scenes, and embodiments \citep{oxe2023,walke2023bridge,khazatsky2024droid,octo2024,wang2024hpt,liu2024rdt,black2024pi0,black2025pi05}. Portable data collection interfaces and human demonstrations further expand the available supervision \citep{chi2024universal,xu2025dexumi,cheng2026tacumi,kareer2024egomimic,zheng2026egoscale}. Nevertheless, acquiring diverse manipulation skills through embodiment-specific demonstrations remains costly.

Foundation models offer an alternative source of transferable knowledge. Vision-language-action models inherit visual and semantic representations from pretrained vision-language models \citep{driess2023palme,brohan2023rt2,kim2024openvla}, while video pretraining provides priors over motion and physical interactions \citep{blattmann2023svd,nvidia2025cosmos}. Recent studies of GPT-6 Astra further explore direct robot control and agentic execution using general-purpose multimodal models \citep{zhang2026astrarobodojo,yang2026astranomy,zhou2026astradirect}. Complementary to these efforts, VTA investigates how the knowledge acquired by powerful general-purpose video foundation models \citep{seedance2026seedance2,minimax2026h3} can be grounded in specialized robot controllers with limited embodiment-specific data.

\paragraph{Video planning and action-grounded execution}
Video-based robot learning exploits future visual prediction as a source of action-relevant information. Predictive policies learn visual dynamics to support action generation \citep{wu2023gr1,cheang2024gr2,hu2024vpp,shen2025videovla,fan2025bimanual}, with recent approaches retaining the benefits of video supervision without necessarily generating future videos at inference time \citep{yuan2026fastwam,ye2026gigaworldpolicy,miao2026internw0delta}. Other approaches explicitly generate visual plans for inverse-dynamics decoding \citep{du2023unipi,li2026vera}, jointly model video and actions \citep{liang2025videopolicy,ye2026dreamzero}, or introduce intermediate visual reasoning before action prediction \citep{huang2025thinkact,ma2025vita}.

The temporal organization of visual predictions is particularly relevant to transferring general-purpose video priors. Causal video-action models generate predictions sequentially \citep{li2026lingbot,zhang2026lingbot2}, while event-grounded world models explore semantic boundaries and variable-duration interactions \citep{li2026wallwm}. VTA uses agent-defined semantic subtasks as generation units, retaining the video foundation model's native joint, bidirectional generation within each event. This formulation separates the temporal extent of visual planning from the frequency of robot control.

Hierarchical control and temporal abstraction have long distinguished high-level planning from low-level action generation \citep{sutton1999options,lynch2019latentplans,ahn2022saycan,belkhale2024rth}. Recent dual-system video policies similarly separate visual prediction from feedback execution \citep{chi2025mind,jia2025video2act}. The interface between these components ranges from goal images \citep{black2024susie,hatch2025ghil} and inverse-dynamics representations \citep{baker2022vpt,ye2024lapa,bu2025univla} to compact latent representations and reusable video key-value features \citep{li2026mola,chen2026lawam,li2026lightwam,cai2026internw0}. Closest to this line of work, VTA compiles an imagined interaction into persistent plan memory jointly shaped by inverse-dynamics reconstruction and feedback action prediction. Rather than directly executing decoded actions or repeatedly conditioning on dense video representations, the controller reuses this action-grounded memory alongside live observations.

\paragraph{Visual conditioning and supervision for robot learning}
Beyond language instructions, multimodal prompts and demonstrations provide flexible interfaces for specifying robot tasks \citep{jiang2022vima,huang2023voxposer,zawalski2024ecot}. Demonstration-conditioned policies explore one-shot imitation and in-context learning \citep{finn2017oneshot,fu2025icrt,vosylius2025instant}, including behavior transfer from human videos across embodiments \citep{jain2024vid2robot,shah2026mimicdroid,zhou2026zerowam}. Video in-context learning further investigates reference-conditioned behavior generation in new visual contexts \citep{zhang2025videoicl}. VTA leverages the multimodal conditioning capabilities of pretrained video models to interpret image, video, and audio references without ICL-specific robot training.

Visual predictions can also supervise robot policy learning. Visual value functions and video-derived rewards provide dense learning signals beyond task-level outcomes \citep{ma2022vip,ma2023liv,sontakke2023roboclip,escontrela2023viper,zeng2024video2reward,lv2026viva}. For offline learning, demonstration transformation, generative simulation, and video generation with inverse dynamics expand the diversity of available training data \citep{mandlekar2023mimicgen,wang2023robogen,chen2025robotwin,jang2025dreamgen}. VTA connects these directions through a shared visual representation that supports reference-conditioned execution, dense reward guidance, and action-labeled demonstration synthesis.%

\section{Transferring Video Priors through Visual Thought}
\label{sec:approach}

\begin{figure*}[t]
    \centering
    \includegraphics[width=\linewidth,trim=0 2.5bp 0 3.3bp,clip]{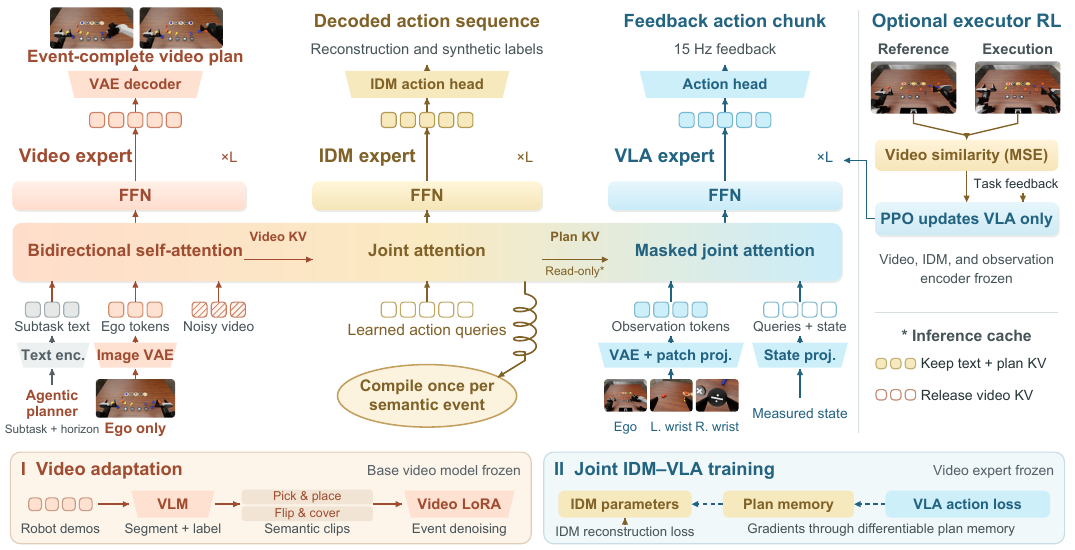}
    \caption{
    \textbf{Architecture of VTA.}
    VTA separates semantic planning from high-frequency execution through action-grounded plan memory. An agentic planner defines a complete semantic subtask, which the video expert imagines as a coherent visual event using the ego view. The IDM compiles this rich visual intention into compact, reusable KV memory, while also decoding actions for motion supervision and synthetic demonstration labeling. The VLA conditions on this memory and live three-view observations to execute the intended behavior through repeated feedback decisions. To learn an execution-relevant interface, Stage I adapts the video expert to the target embodiment using clips segmented at semantic boundaries, while Stage II freezes it and jointly optimizes the IDM and VLA, allowing action-loss gradients to shape the compiled memory. At inference, the dense video cache is released after compilation, preserving event-level intent without burdening the feedback loop. The same visual thought can also provide dense rewards for VLA refinement through PPO.
    }
    \label{fig:pipeline}
\end{figure*}

VTA grounds the behavioral priors of general-purpose video foundation models in closed-loop robot control via event-complete visual thought and action-grounded plan memory (\Cref{fig:pipeline}). Given a complex manipulation instruction, an agentic planner decomposes the task into semantically complete subtasks and invokes a video expert to synthesize each subtask as a coherent visual event. An inverse dynamics model (IDM) then distills each imagined trajectory into compact, action-grounded plan memory, jointly optimized with a vision-language-action (VLA) expert. At runtime, the VLA expert queries this persistent memory alongside live observations to produce high-frequency control commands, bridging slow, event-level visual imagination with rapid physical feedback. We detail event-complete visual thought generation and multimodal behavior specification (\Cref{sec:problem_formulation,sec:boundary_thought,sec:icl_method}), followed by plan compilation, feedback control, and joint training (\Cref{sec:thought_compression,sec:vla_expert,sec:training}).

\subsection{Problem Formulation and Agentic Execution Interface}
\label{sec:problem_formulation}

Consider a manipulation episode specified by a task instruction
$l$, multi-view observations $o_t$, measured robot state $s_t$,
and actions $a_t\in\mathbb R^{d_a}$. We distinguish three temporal
indices: semantic subtask index $k$, physical action index $t$,
and feedback-decision index $n$.

\paragraph{Agentic semantic-subtask planning}
Rather than dividing manipulation into fixed-duration prediction
windows, VTA uses an agentic planner to organize the task into
semantically complete subtasks. At planning boundary $b_k$,
the planner considers the task instruction, current observation,
and available episode history to specify the next subtask:
\begin{equation}
    (l_k,\widetilde H_k)
    =\mathcal P_\omega(l,o_{b_k},h_k),
    \label{eq:agent_planner}
\end{equation}
where $\mathcal P_\omega$ denotes the agentic planner, $h_k$ is the
available episode history, $l_k$ is the subtask instruction, and
$\widetilde H_k$ is the execution
time budget allocated to that subtask, setting the temporal horizon
of the generated plan. The planner specifies a coherent interaction
to be completed, rather than individual robot actions.

\paragraph{Event-complete visual thought}
Conditioned on the current scene and subtask instruction,
the adapted video foundation model imagines the intended
behavior as visual thought:
\begin{equation}
    \begin{aligned}
        \hat v^k &= G_\theta(o_{b_k}^{\mathrm{ego}},l_k,h_k^{\mathrm{vis}},
            \mathcal R_k;\widetilde H_k),\\
        \hat v^k &= \{\hat v^k_0,\ldots,\hat v^k_{\hat H_k}\},
    \end{aligned}
    \label{eq:visual_thought}
\end{equation}
where $G_\theta$ is the video sampler, $o_{b_k}^{\mathrm{ego}}$ is
the ego view of $o_{b_k}$, $h_k^{\mathrm{vis}}$ is the optional visual
history, and $\mathcal R_k$ contains optional image,
video, or audio references. We set $\mathcal R_k=\varnothing$
when no reference is provided.
$\hat H_k$ is the final frame index of the generated sequence
spanning the intended semantic subtask.

This formulation enables fine-grained control over task
specification through multimodal inputs, execution behavior,
and the time allocated to each subtask.

\paragraph{Action-grounded plan compilation}
To make the imagined behavior executable, we retain the
layer-wise attention keys and values associated with
video generation:
\[
    \mathcal V_k=
    \{K_{\mathrm{vid},k}^{(j)},
      V_{\mathrm{vid},k}^{(j)}\}_{j=1}^{L},
\]
where $L$ denotes the number of aligned transformer layers.
The IDM processes this visual context and subtask instruction
to produce a decoded action sequence and compact plan memory:
\begin{equation}
    \hat{a}^{\,k}=D_\phi(\mathcal V_k,l_k),
    \qquad
    M_k=\{K_{\mathrm{idm},k}^{(j)},
          V_{\mathrm{idm},k}^{(j)}\}_{j=1}^{L}.
    \label{eq:compiler}
\end{equation}
Here $D_\phi$ denotes the IDM action decoder, while $M_k$
contains layer-wise keys and values derived from intermediate
IDM action-query states. We also write
$M_k=M_\phi(\mathcal V_k,l_k)$ to emphasize its dependence
on the IDM parameters.

These two outputs serve different purposes. The decoded
sequence $\hat{a}^{\,k}$ provides action labels for offline
learning and defines the execution span
$N_k=|\hat{a}^{\,k}|$. The intermediate memory $M_k$, rather
than the decoded actions themselves, conditions the feedback
expert. Video frames and decoded action rows are temporally
aligned.

\paragraph{Observation-conditioned feedback execution}
At feedback decision $n$, corresponding to physical action
index $t_n$, the VLA expert predicts an action chunk:
\begin{equation}
    \mu_\psi(x_n)\in\mathbb R^{m_n\times d_a},
    \qquad
    x_n=(o_{t_n},s_{t_n},l_k,M_k,h_n^{\mathrm{exec}}),
    \label{eq:executor}
\end{equation}
where $h_n^{\mathrm{exec}}$ contains causal execution history
and $m_n$ denotes the predicted chunk length.

The robot executes the first $p_n\leq m_n$ actions, then
acquires new observations and predicts another chunk using
the same plan memory $M_k$. Execution continues until the
$N_k$-action span is consumed, with the final executed prefix
limited by the remaining span.

The VLA generates its own actions from live observations
conditioned on the compiled behavioral intent.
The generated video $\hat v^k$
remains available as a reference for learning, while its dense
internal cache $\mathcal V_k$ can be released after compilation.

\begin{figure*}[t]
    \centering
    \includegraphics[width=\linewidth,trim=0 5.1bp 0 2.7bp,clip]{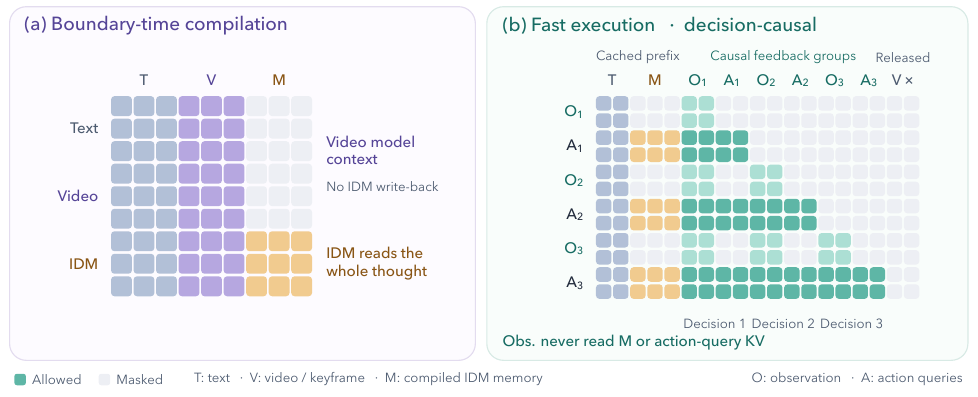}
    \caption{
        \textbf{Directional attention separates visual imagination from causal feedback.}
        Rows represent queries, columns represent keys and values, and light gray cells indicate masked attention. Token counts are schematic.
        \textbf{(a) Event-level compilation.}
        The video expert uses full self-attention over the imagined event, while IDM queries attend to the complete video context and one another to compile visual thought into layer-wise, action-grounded memory.
        \textbf{(b) Causal feedback execution.}
        The compiled memory $M$ and text $T$ become read-only context for the VLA. Observation tokens $O_n$ attend only to text and causal observations, while action queries $A_n$ additionally access the persistent plan memory and preceding action queries, with bidirectional attention within each action chunk.
        This asymmetric attention preserves complete behavioral intent while allowing execution to adapt to live observations without retaining the dense video cache.
    }
    \label{fig:attention_mask}
\end{figure*}

\paragraph{Runtime scheduling}
Once the $N_k$-action execution span is exhausted,
the harness invokes the agentic planner to specify
the next semantic subtask from the updated scene,
if the overall task continues.
Thus, semantic boundaries define the training-time
video segments, whereas action-span exhaustion
triggers runtime replanning.
Implementation details are provided in
\Cref{app:boundaries}.

\subsection{Preserving Video Behavioral Priors}
\label{sec:boundary_thought}

A central design principle of VTA is to preserve the native spatio-temporal modeling of general-purpose video foundation models
when transferring their behavioral knowledge to robotics.
We adapt the video expert to the target robot's appearance
and motion while retaining its pretrained instruction-following
and generation capabilities \citep{minimax2026h3}.

Unlike fixed-window video-action prediction, VTA uses a
semantically complete subtask as the unit of behavioral
imagination. The video expert generates approach, grasp,
transport, and placement within a single coherent visual
event, retaining joint, bidirectional denoising over the
entire intended interaction. This allows different phases
of manipulation to be represented together rather than
committing to short predictions before the complete
interaction has been generated.
This event-complete formulation aligns the planning unit
with instruction-conditioned video generation, helping
preserve the semantic coherence of pretrained behavioral
priors.

During embodiment adaptation, annotated semantic-subtask
boundaries define the video training segments
\citep{sutton1999options,li2026wallwm}. Longer demonstrations
are divided at semantic boundaries, while shorter complete
events remain intact. The segmentation procedure and
alignment of native video blocks are detailed in
\Cref{app:boundaries}.

Beyond specifying a desired outcome, visual thought represents
fine-grained behavioral intent. The instruction $l_k$ may
specify the acting arm, grasp location, execution speed,
approach direction, coordination strategy, or placement
orientation. Consequently, different instructions can produce
distinct manipulation behaviors even when they share the
same target configuration. \Cref{fig:diversity} illustrates
such instruction-conditioned behavioral variation in
simulation and on physical robots.

\subsection{Inherited Multimodal In-Context Learning}
\label{sec:icl_method}

The pretrained video generator can also interpret reference images, videos, and audio as specifications of intended behavior.
Images can specify objects, relations, or illustrated steps; videos can convey interactions and temporal order; audio can provide task or timing cues.
Given the current ego view, instruction, and reference prompt, the video expert generates a video depicting the corresponding robot behavior:
\begin{equation}
 \hat v^{\mathrm{ref}}
 =G_\theta(o_0^{\mathrm{ego}},l,\varnothing,\mathcal R;\widetilde H).
 \label{eq:reference_conditioning}
\end{equation}
Here $\mathcal R$ is the reference prompt, $\widetilde H$ is the allocated execution time budget, and episode history is omitted for simplicity.
References may depict different agents, scenes, or visual styles from those encountered during robot execution.

The resulting visual thought passes through the same IDM and VLA experts as a language-conditioned plan (\Cref{eq:compiler,eq:executor}).
All model parameters remain fixed during this reference-conditioned execution, without an ICL-specific robot training stage or test-time update.
VTA thus translates the behavior specified by a reference into robot actions through its existing execution interface \citep{jain2024vid2robot,vosylius2025instant,zhang2025videoicl}.
\Cref{sec:icl_results} presents examples of reference-conditioned execution.
\subsection{Action-Grounded Plan Compilation}
\label{sec:thought_compression}

Although visual thought provides a rich behavioral plan,
directly conditioning every feedback decision on dense video
features incurs substantial computational overhead.
Moreover, visual features alone do not explicitly align
the imagined interaction with the target embodiment's
action space.

VTA addresses both challenges through an IDM that compiles
the complete imagined event into compact, action-grounded
plan memory. Building on video-to-action and latent-action
modeling \citep{du2023unipi,ye2024lapa,bu2025univla},
the IDM learns intermediate representations that support
both action reconstruction and downstream feedback control.

At transformer layer $j$, IDM action queries attend to
the complete video-generation context and to one another:
\begin{equation}
    z_{\mathrm{idm},k}^{(j+1)}
    =F_\phi^{(j)}\!\left(
        z_{\mathrm{idm},k}^{(j)},
        K_{\mathrm{vid},k}^{(j)},
        V_{\mathrm{vid},k}^{(j)};l_k
    \right).
    \label{eq:idm_layer}
\end{equation}
Here $z_{\mathrm{idm},k}^{(j)}$ denotes the IDM action-query
states, and $F_\phi^{(j)}$ is the corresponding transformer
layer update. The queries are temporally aligned with the
imagined motion, and their intermediate layer-wise keys
and values constitute the plan memory $M_k$.

Layer-aligned attention allows IDM queries to read the
video context despite differences in hidden dimensions. The attention
formulation and projection details are provided in
\Cref{app:expert_interface}.

The IDM is jointly trained with the VLA expert so that
its intermediate representation is shaped by both
inverse-dynamics reconstruction and downstream
feedback-action prediction (\Cref{sec:training}).
This encourages the memory to retain information that
is both grounded in the depicted motion and useful
for observation-conditioned execution.
At inference, the compiled memory remains read-only
throughout the semantic event's execution span.

\subsection{High-Frequency Feedback Action Expert}
\label{sec:vla_expert}
Conditioned on the compiled plan memory, the VLA expert grounds visual thought in high-frequency, observation-conditioned action prediction.
As defined in \Cref{eq:executor}, it combines persistent IDM plan memory with the subtask instruction, current ego and wrist observations, measured robot state, and causal execution history. While the compiled memory preserves the intended behavior throughout a semantic subtask, live observations allow the VLA to continuously adapt its actions to the evolving physical state.

This separation is implemented through directional, layer-aligned attention between the video, IDM, and VLA experts. The IDM queries attend to the complete imagined event, whereas VLA action queries access the compiled IDM memory together with current and past observations. To preserve causal feedback, observation tokens attend only to text and causally available observations, while action queries additionally read the plan memory and permitted action history. Neither observation nor action tokens directly access the dense video cache during execution. \Cref{fig:attention_mask} illustrates these attention constraints, with the formal token sets, positional encoding, and query construction detailed in \Cref{app:expert_interface}.

The VLA predicts action chunks using parallel learned action queries, each responsible for one action row. Its supervised objective penalizes action prediction errors and discrepancies in within-chunk motion (\Cref{app:training}). At each feedback decision, only a prefix of the predicted chunk is executed before incorporating new observations and generating the next chunk. By reusing the same event-level plan memory across these feedback updates, VTA decouples the semantic horizon of behavioral imagination from the temporal resolution of physical control.

\subsection{Two-Stage Training}
\label{sec:training}

VTA transfers pretrained video behavioral knowledge into robot execution through two supervised stages. The first adapts the general-purpose video foundation model to the target embodiment, while the second jointly trains the IDM and VLA experts to ground imagined behaviors in robot actions and feedback control.

\paragraph{Stage I: embodiment-aware video planning}
We adapt the pretrained video foundation model on robot demonstration videos using low-rank adapters (LoRA) on its attention projections, optimized with conditional flow matching \citep{hu2021lora,lipman2022flow}. The video sampler $G_\theta$ in \Cref{eq:visual_thought} uses the velocity field $u_\theta$. For a training event $k$, let $c_k=(o_{b_k}^{\mathrm{ego}},l_k,h_k^{\mathrm{vis}})$ denote the conditioning without an external reference, with the target clip setting the video length. Let $z_1$ denote the encoded target clip, $\epsilon\sim\mathcal N(0,I)$ a Gaussian noise sample, and $\tau\in[0,1]$ the flow time. We interpolate between noise and data according to $z_\tau=\tau z_1+(1-\tau)\epsilon$, yielding the target velocity $z_1-\epsilon$:
\begin{equation}
    \mathcal L_{\mathrm{video}}
    =
    \mathbb E_{z_1,\epsilon,\tau}
    \left[
        \left\|
        u_\theta(z_\tau,\tau\mid c_k)
        -(z_1-\epsilon)
        \right\|_{\mathrm{tgt}}^2
    \right].
    \label{eq:video_training}
\end{equation}
The squared norm is restricted to target video positions. Only the attention-projection LoRA parameters are updated; the base video model, visual VAE, and text encoder remain frozen. Adaptation uses semantic-event video segments rather than fixed-length control-aligned rollouts, preserving joint video generation over each event. Dataset construction, loss masking, and adapter configurations are detailed in \Cref{sec:eval_setup,app:training}.

\paragraph{Stage II: joint plan grounding and feedback learning}
With the adapted video expert frozen, we jointly optimize the IDM parameters $\phi$ and VLA parameters $\psi$:
\begin{equation}
    \mathcal L_{\mathrm{joint}}(\phi,\psi)
    =
    \lambda_{\mathrm{IDM}}\mathcal L_{\mathrm{IDM}}(\phi)
    +
    \lambda_{\mathrm{VLA}}\mathcal L_{\mathrm{act}}(\phi,\psi).
    \label{eq:joint_training}
\end{equation}
The two objectives provide complementary supervision: $\mathcal L_{\mathrm{IDM}}$ grounds the IDM in the target embodiment by reconstructing robot actions from visual motion, while $\mathcal L_{\mathrm{act}}$ trains the VLA to predict actions conditioned on live observations and compiled memory.

Crucially, action reconstruction alone does not ensure that the IDM's intermediate representations retain the visual information most useful for feedback execution. We therefore allow the VLA action loss to shape the IDM through the differentiable plan memory:
\begin{equation}
    \nabla_\phi\mathcal L_{\mathrm{act}}
    =
    \left(
        \frac{\partial M_k}{\partial\phi}
    \right)^{\!\top}
    \nabla_{M_k}\mathcal L_{\mathrm{act}}.
    \label{eq:plan_gradient}
\end{equation}
This downstream supervision shapes the IDM to distill execution-relevant behavioral information from dense video representations into compact, action-grounded memory. In conjunction with inverse-dynamics supervision, the learned memory captures intended interactions and motion while providing the VLA with actionable guidance for observation-conditioned control. Gradients propagate through the IDM-VLA interface but stop at the frozen video-generation context.

With limited embodiment-specific demonstrations, we augment both the motion and appearance in training videos. On RoboDojo, reversed segments expose the IDM to a wider range of motions and teach the VLA to follow the motion specified by visual thought. RGB perturbations encourage the IDM to infer actions from motion and interaction cues across changes in color and background appearance (\Cref{app:training}).

\section{Learning from Visual Thought}
\label{sec:learning}

Beyond guiding closed-loop execution, visual thought provides
an explicit behavioral reference for robot policy learning.
We explore two complementary routes: online reinforcement
learning, where visual thought supplies dense reward guidance
for refining physical execution (\S\ref{sec:sparse_rl}),
and offline policy learning, where the video expert and IDM
synthesize action-labeled demonstrations without additional
robot interaction (\S\ref{sec:synthetic_method}). Both reuse
imagined behavior as a source of supervision, extending
visual thought beyond an execution condition.

\subsection{Reinforcement Learning with Dense Video Reward}
\label{sec:sparse_rl}

Although joint supervised training grounds visual thought in
robot actions, physical execution can still deviate from the
intended behavior. We therefore refine the VLA expert through
reinforcement learning, using visual thought as dense intermediate
guidance alongside task-completion feedback.
The video expert, IDM, and observation encoder remain frozen,
while PPO updates only the VLA actor.
The policy uses the decision context $x_n$ defined in
\Cref{eq:executor}, with plan memory $M_k$ fixed throughout
each execution span.

The reward combines task success with video-based guidance:
\begin{equation}
    r_n=r_n^{\mathrm{task}}+\alpha r_n^{\mathrm{video}},
    \qquad r_n^{\mathrm{task}}\in\{0,1\},
    \label{eq:sparse_reward}
\end{equation}
where $\alpha>0$ controls the contribution of dense visual
guidance. The task reward evaluates completion, while the
video reward encourages execution to follow the intermediate
interactions and motion specified by visual thought.

\paragraph{Video similarity as dense guidance}
\label{sec:video_reward}

\begin{figure*}[t]
\centering
\includegraphics[width=\linewidth,trim=0 132bp 0 150bp,clip]{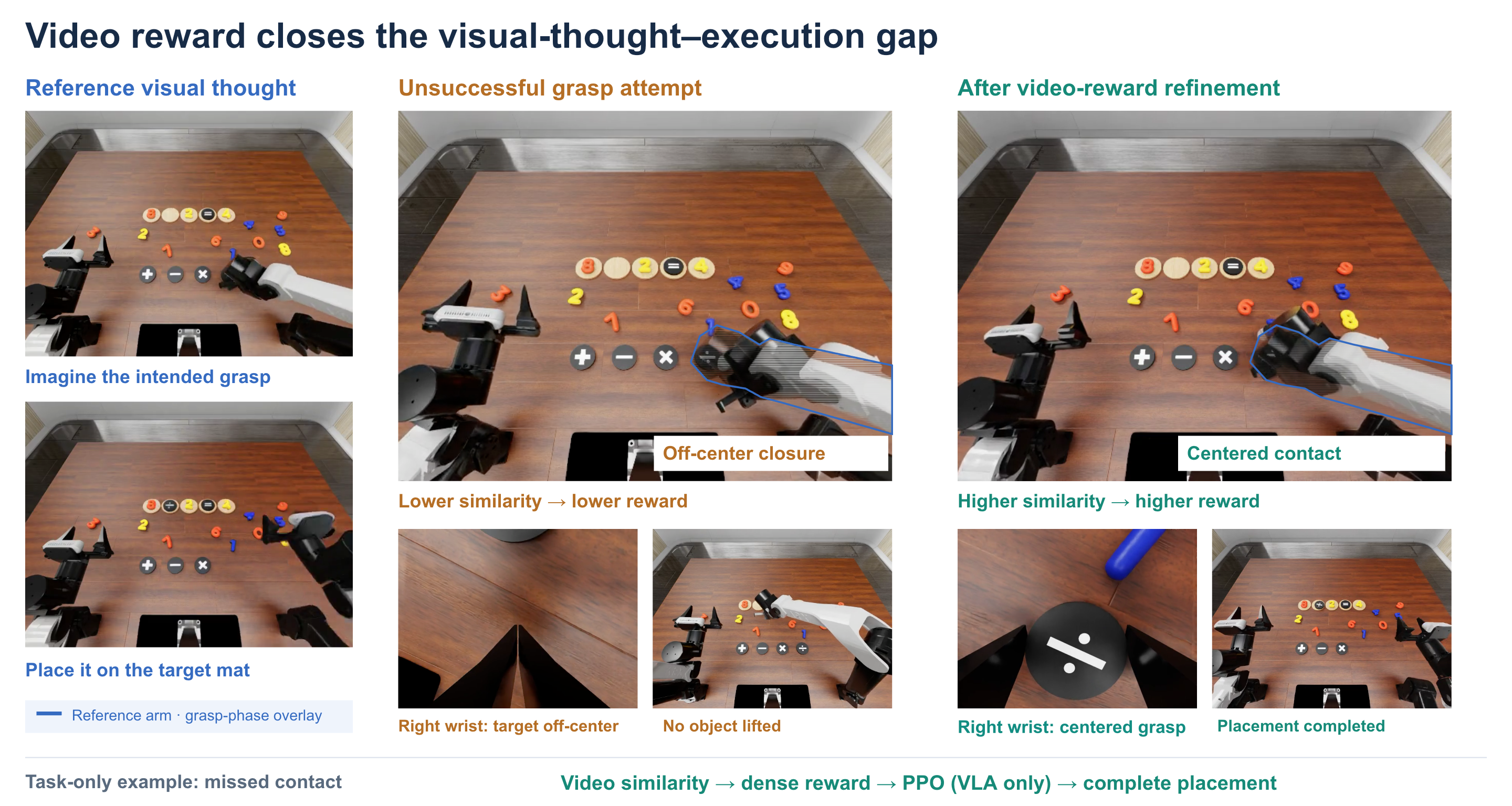}

\caption{\textbf{Visual thought guides precise manipulation through dense video rewards.}
The reference visual thought (left) specifies the intended grasp, transport, and placement of the division-symbol disk to complete $8\div2=4$.
With task-only reinforcement learning (center), the policy fails to secure the disk due to off-center gripper closure.
Adding video-similarity rewards (right) aligns execution with the imagined motion, enabling a successful grasp and placement.
This demonstrates how visual thought provides dense intermediate supervision beyond sparse task outcomes to bridge behavioral intent and physical execution.}

\label{fig:execution_cases}
\end{figure*}

For semantic subtask $k$, let $y_i^k$ denote an execution
image temporally aligned with visual-thought frame
$\hat v_i^k$. We compare the two in the same camera view
and image coordinate system using pixel-wise mean squared error:
\begin{equation}
    D_i=\operatorname{MSE}(y_i^k,\hat v_i^k)
    =\frac{1}{P}\sum_{p=1}^{P}
    (y_{i,p}^k-\hat v_{i,p}^k)^2,
    \qquad r_i^{\mathrm{video}}=-D_i.
    \label{eq:vta_reward}
\end{equation}
Here $P$ is the number of compared pixel-channel values.
For frame indices $\mathcal I_n$ aligned with the executed
action prefix at feedback decision $n$, we compute the
mean video reward:
\begin{equation}
    r_n^{\mathrm{video}}
    =\frac{1}{|\mathcal I_n|}
    \sum_{i\in\mathcal I_n}r_i^{\mathrm{video}}.
    \label{eq:video_reward_aggregation}
\end{equation}
This reward serves two complementary purposes.
First, it penalizes deviations from the intermediate
interactions and motion specified by visual thought,
providing dense behavioral guidance beyond sparse
task-completion feedback.
Second, averaging over the executed prefix normalizes
the reward magnitude across different prefix lengths,
preventing longer prefixes from receiving larger penalties
solely due to the number of evaluated frames.
This provides a more consistent reward scale for
decision-level value estimation and policy optimization.
\Cref{fig:execution_cases} illustrates how dense visual
guidance supports a complete grasp-and-place sequence.

\paragraph{Policy optimization}
We initialize a stochastic policy $\pi_\psi$ with Gaussian
exploration around the supervised VLA's predicted actions
and optimize it using PPO \citep{schulman2017ppo}.
For an executed action prefix $u_n$ at feedback decision $n$,
the likelihood ratio and clipped actor objective are
\begin{equation}
    \begin{aligned}
    q_n(\psi)&=
    \frac{\pi_\psi(u_n\mid x_n)}
    {\pi_{\psi_{\mathrm{old}}}(u_n\mid x_n)},
    \\
    \mathcal L_{\mathrm{PPO}}
    &=-\mathbb E_n\Bigl[\min\Bigl(q_n\hat A_n,\\
    &\qquad
        \operatorname{clip}(q_n,1-\varepsilon,1+\varepsilon)
        \hat A_n
    \Bigr)\Bigr],
    \end{aligned}
    \label{eq:ppo}
\end{equation}
where $\varepsilon$ is the clipping threshold and
$\hat A_n$ is the decision-level advantage estimated
from the combined reward using generalized advantage
estimation \citep{schulman2016gae}.
The policy likelihood includes only executed actions
within each predicted chunk; unexecuted predictions
do not contribute to the update.
Action-prefix likelihoods and advantage estimation
are detailed in \Cref{app:ppo_details}.
The critic is used only during training and discarded
at deployment.

\subsection{Offline Policy Training with Synthetic Demonstrations}
\label{sec:synthetic_method}

\begin{figure*}[t]
\centering
\leavevmode\vbox{\offinterlineskip
  \hbox{\includegraphics[width=.95\linewidth,trim=0 777bp 0 165bp,clip]{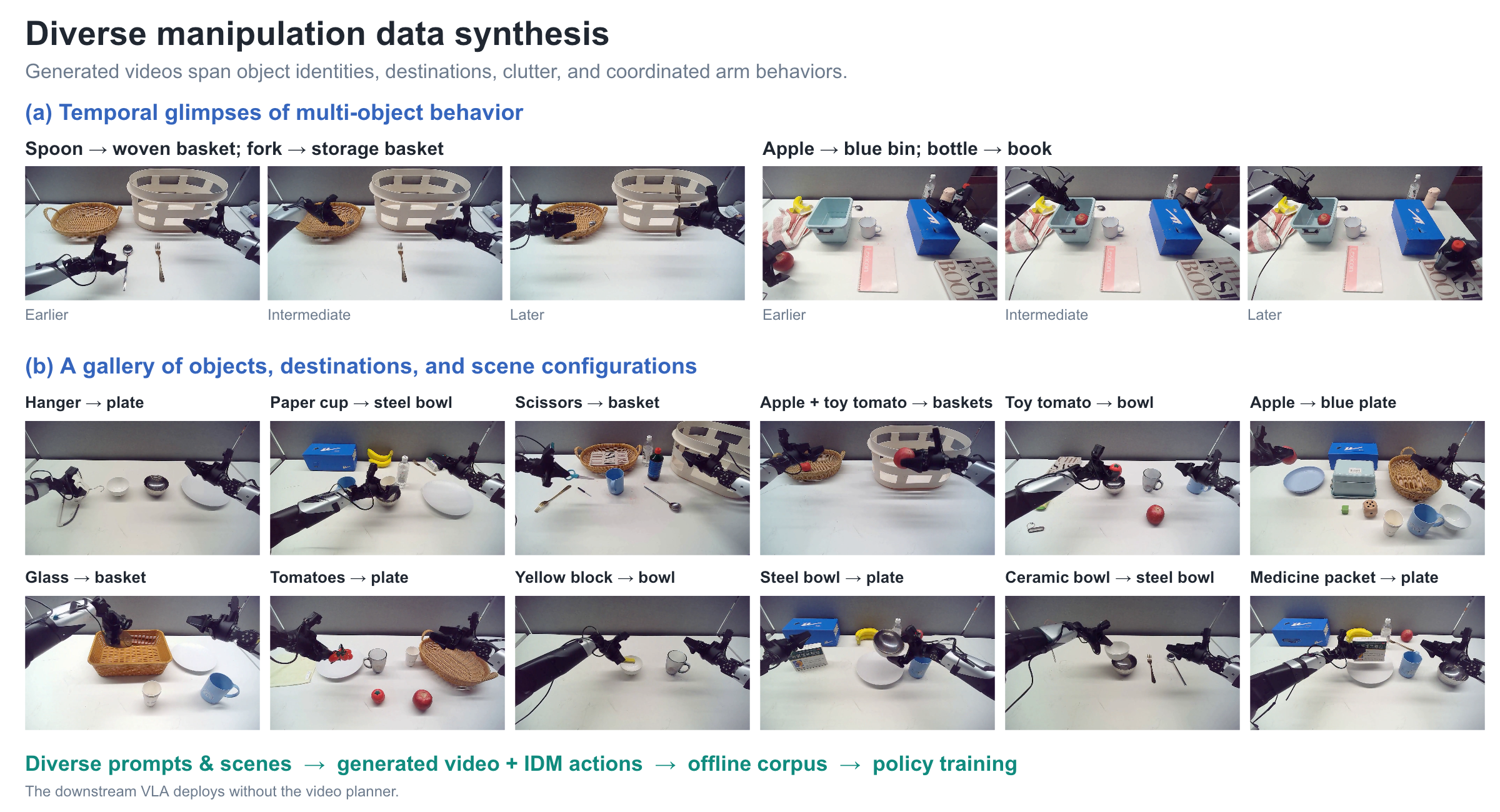}}%
  \hbox{\includegraphics[width=.95\linewidth,trim=0 131bp 0 560bp,clip]{src/data_engine.png}}%
}

\caption{
    \textbf{VTA turns imagined behaviors into action-labeled demonstrations.}
    \textbf{(a)} Generated videos capture coherent multi-object interactions and their temporal progression.
    \textbf{(b)} Diverse instructions and initial scenes yield variations in object selection, manipulation, and placement.
    Pairing these generated trajectories with IDM-decoded actions provides scalable supervision for downstream policies without additional real-world data collection.
}

\label{fig:data_engine}
\end{figure*}

Visual thought can also transfer imagined manipulation
behaviors into the parameters of a downstream policy.
Rather than using the generated video as a reward reference,
we combine the video expert and IDM to synthesize
action-labeled demonstrations for supervised policy learning,
without physically executing the imagined behaviors.

Given initial ego views, diverse task instructions, optional
multimodal references, and a specified video generation
horizon, the video expert generates intended manipulation
trajectories, while the IDM decodes temporally aligned
robot actions. The resulting synthetic dataset is
\begin{equation}
\begin{aligned}
    \mathcal D_{\mathrm{syn}}
    = \big\{&(l,\mathcal R,o_0^{\mathrm{ego}},\widetilde H,
             \hat v,\hat a):\\
    &\hat v=G_\theta(
        o_0^{\mathrm{ego}},l,\varnothing,\mathcal R;\widetilde H),\\
    &\hat a=D_\phi(\mathcal V,l)
    \big\},
\end{aligned}
    \label{eq:synthetic_corpus}
\end{equation}
where $\widetilde H$ is the allocated execution time
budget, and $\mathcal V$ denotes the
video-generation context associated with $\hat v$.
The reference input $\mathcal R$ may contain images,
videos, or audio; setting $\mathcal R=\varnothing$
yields ordinary instruction-conditioned demonstrations.
A VLM filters generated samples for visual quality
and consistency with their task specifications.

We fine-tune a separate policy $\pi_\xi$ on the
retained video--action demonstrations.
Let $\hat o_{\leq t_n}$ denote the causal visual
observations from a generated trajectory up to
action index $t_n$ at decision $n$. The supervised objective for
predicting an $m_n$-step action chunk is
\begin{equation}
    \mathcal L_{\mathrm{syn}}(\xi)=
    \mathbb E_{\mathcal D_{\mathrm{syn}},n}\!\left[
    \ell_{\mathrm{sup}}\!\left(
        \pi_\xi(\hat o_{\leq t_n},l,\mathcal R),
        \hat a_{t_n:t_n+m_n-1}
    \right)\right],
    \label{eq:synthetic_icl_loss}
\end{equation}
where $m_n$ denotes the action-chunk length.
When references are provided, they remain part of
the downstream policy's task specification.
This differs from VTA's own reference-conditioned
execution, which requires no ICL-specific training
(\Cref{sec:icl_method}).

At deployment, the learned policy acts directly from
its observations and task specification without
the video expert or IDM.
Thus, visual thought serves two complementary learning
roles: providing dense guidance for refining an existing
feedback policy and generating action-labeled supervision
for learning new behaviors in a standalone policy.
\Cref{sec:data_engine} reports the downstream policy results,
and \Cref{fig:data_engine} illustrates the diversity
of synthesized manipulation behaviors.

\section{Experimental Evaluation}
\label{sec:experiments}

Our experiments investigate whether generalizable manipulation knowledge can be acquired from general-purpose video foundation models and grounded in robot control with limited embodiment-specific data. We first assess the transferability of behavioral knowledge from pretrained video models under a common target-embodiment adaptation protocol (\Cref{sec:backbone_transfer}) and evaluate how effectively this knowledge translates into generalizable robot execution across simulation benchmarks and unseen real-world tasks (\Cref{sec:sim_results,sec:real_transfer}). We then analyze the architectural mechanisms that preserve and ground such knowledge in efficient closed-loop control (\Cref{sec:design_analysis,sec:efficiency}). Finally, we explore how visual thought enables fine-grained instruction following and multimodal in-context learning, and provides learning supervision beyond recorded robot demonstrations (\Cref{sec:behavior_control,sec:icl_results,sec:learning_results}).

\begin{figure*}[t]
    \centering
    \setlength{\abovecaptionskip}{2pt}
    \includegraphics[width=\linewidth,trim=0 5.3bp 0 6.3bp,clip]{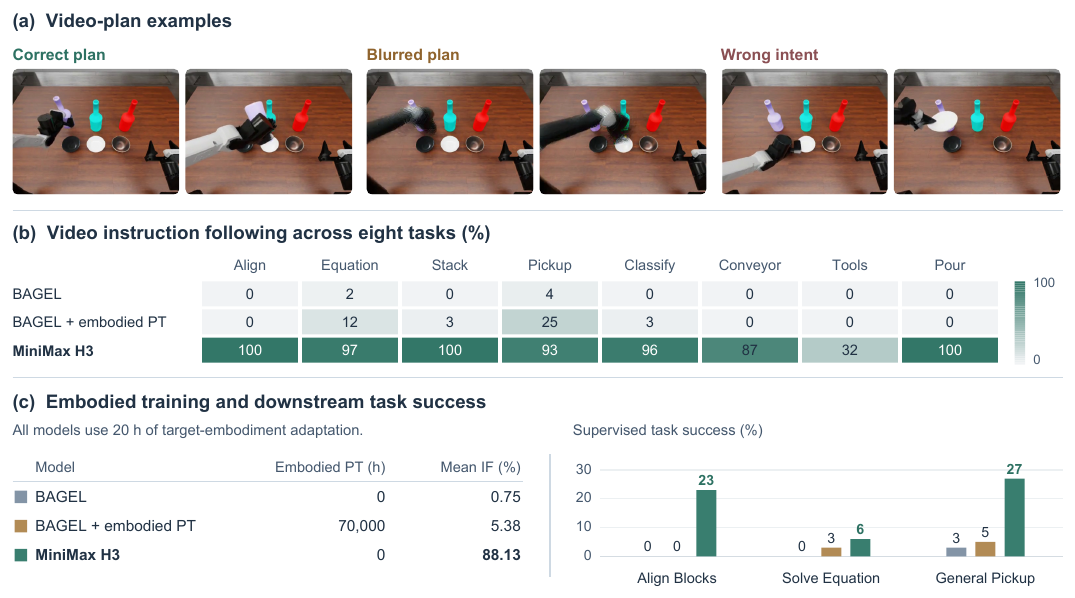}
\caption{
    \textbf{Transferring behavioral knowledge from general-purpose video foundation models.}
    \textbf{(a)} Actionable visual thought requires both visual fidelity and semantic correctness: blurred generations obscure physical interactions, while semantically incorrect generations depict unintended behaviors.
    \textbf{(b)} Video instruction following (IF) across eight RoboDojo-Open tasks demonstrates the substantially broader instruction-aligned behavioral repertoire of MiniMax H3 compared with both BAGEL configurations.
    \textbf{(c)} Under the same approximately 20-hour target-embodiment adaptation budget, H3 substantially outperforms both general-purpose pretrained BAGEL and BAGEL with continued pretraining on approximately 70,000 hours of embodied data in video instruction following and downstream task success, supporting the transfer of rich behavioral priors without extensive embodied pretraining.
}

    \label{fig:backbone_transfer}
\end{figure*}

\subsection{Evaluation Setup}
\label{sec:eval_setup}

\paragraph{Simulation benchmarks}
We evaluate on two complementary simulation benchmarks.
RoboDojo-Open \citep{chen2026robodojo} evaluates task
completion under open-vocabulary instructions across eight
tasks: Align Blocks, Solve Equation, Stack Blocks by
Language, General Pickup, Classify Objects by Language,
Pick from Conveyor by Image, Store Tools in Toolbox,
and Pour by Language.
We evaluate 100 episodes per task and report success rates and their unweighted mean.
RoboTwin~2.0 \citep{chen2025robotwin} evaluates visual
generalization across 50 tasks.
We use its Clean-to-Random (C2R) setting, where policies
are trained exclusively on clean scenes and evaluated
on randomized scenes, with 100 trials per task.

\paragraph{Real-robot protocol}
We evaluate on the AgileX NERO platform
\citep{agilexnero}, using three camera views and
robot actions at 30\,Hz.
Embodiment adaptation uses approximately 20 hours of
robot demonstrations for video expert adaptation and
IDM-VLA training.
Supervised policy baselines use the same demonstrations
for target-embodiment adaptation.
We evaluate five tasks excluded from the adaptation task set, with no
task-specific fine-tuning. Each learned policy runs 20 trials per task.
Astra direct control runs 5 trials per task because of its longer
execution time.
These tasks test semantic instruction following,
including object relations and obstacle-constrained
approach routes (\Cref{sec:real_transfer,app:full_results}).

\paragraph{Model instantiations and controls}
For RoboDojo-Open, we adapt the video foundation model
via LoRA using approximately 20 hours of official
simulation demonstrations.
Details of the model architecture, training protocols,
and latency measurements are provided in
\Cref{app:implementation,app:training,app:latency}.

\begin{table*}[t]
\centering

\caption{
    \textbf{RoboDojo-Open comparison.}
    We report task success rates (\%) and their unweighted mean across eight open-vocabulary manipulation tasks, alongside a separate video instruction-following (IF) diagnostic that evaluates generated plans rather than physical task completion.
    Public baseline results are drawn from the official leaderboard \citep{robodojo2026leaderboard}, with embodied pretraining (PT) hours taken from the corresponding method papers.
    VTA uses only 20 hours of target-embodiment adaptation without additional embodied pretraining. GPT-6 judges IF from the task prompt and predicted video, with supplementary human review.
}

\label{tab:robodojo_main}
\setlength{\tabcolsep}{3pt}
\small
\fitwidth{%
\begin{tabular}{lrrrrrrrrrr}
\toprule
Method & \shortstack{Embodied\\PT (h)} & Align & Eq. & Stack & Pickup & Class. & Conv. & Tools & Pour & \shortstack{Open\\mean} \\
\midrule
InternW0-$\Delta$~\citep{miao2026internw0delta} & $>20{,}000$ & 0.00 & 0.00 & 18.67 & 62.67 & 0.00 & 0.00 & 0.00 & 0.00 & 10.17 \\
MolmoAct2~\citep{fang2026molmoact2} & $>900$ & 0.00 & 0.00 & 0.00 & 35.33 & 0.00 & 0.00 & 0.00 & 0.00 & 4.42 \\
Xiaomi-Robotics-1~\citep{xiaomi2026robotics1} & $>100{,}000$ & 0.00 & 0.00 & 0.00 & 28.00 & 0.67 & 0.00 & 0.00 & 0.00 & 3.58 \\
$\pi_{0.5}$~\citep{black2025pi05} & $>10{,}000$ & 0.00 & 0.00 & 0.00 & 12.00 & 0.00 & 1.33 & 0.00 & 0.00 & 1.67 \\
OpenWAM-$\alpha$~\citep{wang2026openwam} & $\sim6{,}400$ & 0.00 & 0.00 & 0.00 & 8.67 & 0.00 & 0.00 & 0.00 & 0.00 & 1.08 \\
GigaWorld-Policy-0~\citep{ye2026gigaworldpolicy} & $\sim10{,}000$ & 0.00 & 0.00 & 0.00 & 4.00 & 0.00 & 0.00 & 0.00 & 0.00 & 0.50 \\
$\pi_0$~\citep{black2024pi0} & $>10{,}000$ & 0.00 & 0.00 & 0.00 & 2.00 & 0.00 & 0.00 & 0.00 & 0.00 & 0.25 \\
\midrule
\multicolumn{11}{l}{\textit{Video instruction following (\%; not task success rate)}} \\
\shortstack[l]{VTA video instruction\\following} & 0 & 100.00 & 97.00 & 100.00 & 93.00 & 96.00 & 87.00 & 32.00 & 100.00 & 88.13 \\
\midrule
VLA-only (ours) & 0 & 0.00 & 2.00 & 0.00 & 5.00 & 0.00 & 0.00 & 0.00 & 0.00 & 0.88 \\
WAM open loop & 0 & 10.00 & 5.00 & 0.00 & 16.00 & 0.00 & 0.00 & 0.00 & 0.00 & 3.88 \\
VLA-only + PPO & 0 & 0.00 & 4.00 & 0.00 & 9.00 & 0.00 & 0.00 & 0.00 & 0.00 & 1.63 \\
VTA w/o RL & \textbf{0} & 23.00 & 6.00 & 0.00 & 27.00 & 0.00 & 0.00 & 0.00 & 0.00 & 7.00 \\
\rowcolor{vtatable}
VTA & \textbf{0} & 67.00 & 54.00 & 23.00 & 77.00 & 31.00 & 0.00 & 0.00 & 0.00 & 31.50 \\
\bottomrule
\end{tabular}}
\par\smallskip
\end{table*}

\begin{table*}[t]
\centering

\caption{
    \textbf{RoboTwin~2.0 generalization under scene randomization.}
    We evaluate task success rates (\%) on clean (C2C) and randomized (C2R) scenes after training on clean data.
    The average weights both settings equally, while the C2C-to-C2R drop, measured in percentage points, quantifies performance degradation under scene randomization.
}

\label{tab:robotwin_main}
\begin{tabular}{lcccc}
\toprule
Method & Average $\uparrow$ & C2C $\uparrow$ & \textbf{C2R} $\uparrow$ & \textbf{Drop} $\downarrow$ \\
\midrule
$\pi_{0.5}$~\citep{black2025pi05} & 58.33 & 70.66 & 46.00 & 24.66 \\
GigaBrain-0.7~\citep{gigabrain2026gb07} & 67.36 & 66.80 & 67.92 & $-1.12$ \\
Qwen-RobotManip-Context~\citep{yuan2026qwenrobotmanip} & 77.05 & 84.70 & 69.40 & 15.30 \\
InternW0~\citep{cai2026internw0} & 75.60 & 83.20 & 68.00 & 15.20 \\
PatchWAM~\citep{wang2026patchwam} & 79.14 & \textbf{91.56} & 66.72 & 24.84 \\
ME-Dex-1.0~\citep{zhang2026medex} & 78.85 & 89.58 & 68.12 & 21.46 \\
\midrule
\rowcolor{vtatable}
VTA (ours) & \textbf{85.08} & 86.36 & \textbf{83.80} & 2.56 \\
\bottomrule
\end{tabular}
\end{table*}

\subsection{Behavioral Generalization from Video Foundation Models}
\label{sec:backbone_transfer}

We first investigate whether general-purpose video foundation models can serve as a source of transferable manipulation knowledge without extensive embodied pretraining and to what extent this knowledge can be grounded in robot execution. We compare three video backbones within VTA: the general-purpose BAGEL checkpoint, BAGEL with continued pretraining on approximately 70,000 hours of heterogeneous embodied data, and the general-purpose MiniMax H3 checkpoint \citep{deng2025bagel,minimax2026h3}. All three use the same approximately 20 hours of target-embodiment adaptation data and the same VTA execution interface. We evaluate both video instruction following (IF) and downstream robot execution success across eight tasks in RoboDojo-Open (\Cref{app:full_results}).

\paragraph{Transferring manipulation knowledge from general-purpose video models}
Continued embodied pretraining improves BAGEL's mean video IF rate from 0.75\% to 5.38\%. In contrast, MiniMax H3 achieves 88.13\% under the same target-embodiment adaptation protocol, without additional embodied pretraining (\Cref{fig:backbone_transfer}(c)). H3 outperforms both BAGEL configurations across all eight tasks, achieving at least 87\% IF on seven tasks, while embodied-pretrained BAGEL reaches at most 25\% (\Cref{fig:backbone_transfer}(b)). These results highlight that a powerful general-purpose video foundation model can exhibit a substantially broader repertoire of instruction-aligned manipulation behaviors after limited embodiment-specific adaptation than a model exposed to extensive embodied pretraining. Although differences in architecture, scale, and pretraining data preclude attributing this advantage to any single factor, the results suggest that acquiring broad manipulation knowledge need not rely exclusively on large-scale embodied pretraining.

\paragraph{From visual knowledge to physical execution}
Does stronger visual instruction following translate into better robot execution? After supervised adaptation, robot execution success follows the same ordering across the three video backbones, with mean success rates of 0.38\%, 1.00\%, and 7.00\%, respectively. On General Pickup in unseen clutter, success rates increase from 3\% and 5\% for the two BAGEL configurations to 27\% for H3; on Align Blocks, H3 achieves 23\%, while both BAGEL configurations remain at zero (\Cref{fig:backbone_transfer}(c)). However, absolute execution success remains far below video instruction following.

Qualitative examples in \Cref{fig:backbone_transfer}(a) illustrate two requirements for actionable visual thought: visual fidelity and semantic correctness. In the bottle-pouring task, a blurred prediction obscures the grasp configuration, making action grounding ambiguous, while a semantically incorrect prediction depicts lifting the bowl instead of pouring from the bottle. Even when both requirements are satisfied, successful execution is not guaranteed. On Pour, H3 achieves 100\% video IF but 0\% robot execution success, highlighting the substantial gap between generating a correct visual plan and physically realizing it. These findings suggest that acquiring behavioral knowledge and developing the motor proficiency to realize it are distinct learning problems. This distinction motivates the reinforcement learning refinement of the executor in \Cref{sec:rl_results}.%
\subsection{Simulation Benchmark Results}
\label{sec:sim_results}

\subsubsection{Open-Vocabulary Task Completion}
\label{sec:open_results}

\begin{table*}[t]
\centering

\caption{
    \textbf{Real-world task generalization and execution efficiency.}
    We report task success rates (\%) and average task completion time across five held-out manipulation tasks. Astra direct control runs five trials per task, and all other methods run 20.
    The Obstacle task additionally evaluates fine-grained instruction following, requiring the robot to reach a target through an instruction-specified approach route.
}

\label{tab:real_transfer}
\fitwidth{
\begin{tabular}{lrrrrrrr}
\toprule
Method & Cube2Cup & Cover Cube & Cup2Basket
& General PnP & Obstacle & Avg. & Avg. Time \\
\midrule
$\pi_{0.5}$~\citep{black2025pi05}
& 35 & 0 & 20 & 15 & 0 & 14 & $\sim$15 s \\
Fast-WAM~\citep{yuan2026fastwam}
& 5 & 0 & 10 & 5 & 0 & 4 & $\sim$25 s \\
Astra (direct control)
& \textbf{100} & \textbf{100} & 60
& \textbf{100} & 60 & \textbf{84} & $\sim$15 min \\
\rowcolor{vtatable}
VTA (ours)
& 90 & 60 & \textbf{65} & 95
& \textbf{95} & 81 & $\sim$25 s \\
\bottomrule
\end{tabular}}
\end{table*}

\begin{figure*}[t]
\centering
    \includegraphics[width=\linewidth,trim=0 18bp 0 30bp,clip]{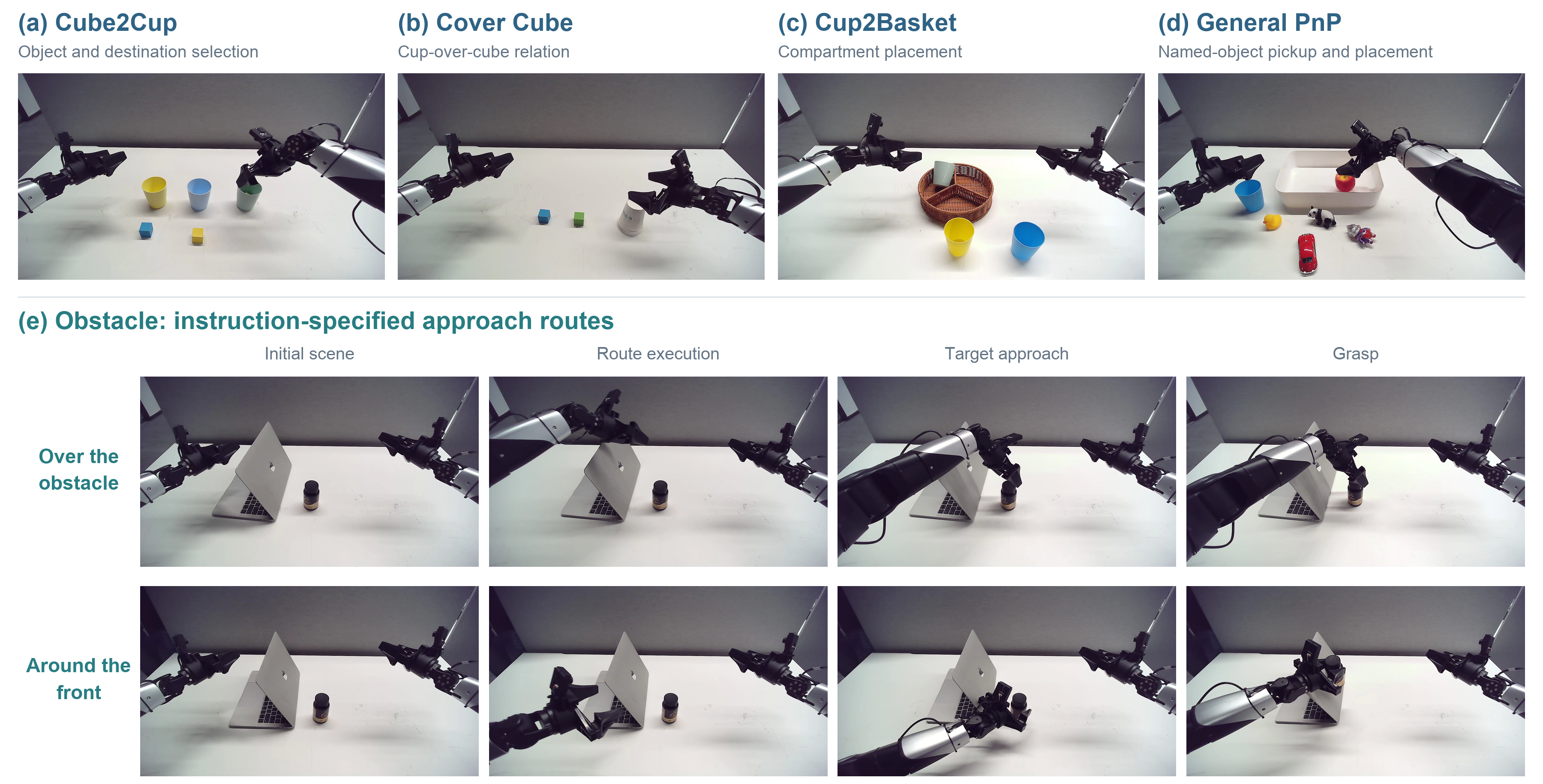}

\caption{
    \textbf{Generalization to unseen tasks and instruction-specified behaviors.}
    \textbf{(a--d)} VTA generalizes to unseen object interactions involving selection, containment, and placement.
    \textbf{(e)} Beyond reaching the target, VTA follows distinct approach routes specified by language, passing over or around an obstacle.
    These examples demonstrate that visual thought preserves not only task goals but also how the intended behavior should unfold.
}

\label{fig:transfer}
\end{figure*}

As discussed in \Cref{sec:backbone_transfer}, VTA achieves strong visual instruction following (88.13\%) but limited task success (7.00\%) on RoboDojo-Open after supervised adaptation. To narrow this execution gap, we refine the VLA expert through reinforcement learning while keeping the video expert and IDM frozen. Mean task success increases to 31.50\%, with Stack Blocks by Language and Classify Objects by Language improving from zero to 23\% and 31\%, respectively. VTA substantially outperforms InternW0-$\Delta$ \citep{miao2026internw0delta}, a strong public baseline achieving 10.17\% success (\Cref{tab:robodojo_main}). These results suggest that interaction-driven policy refinement can unlock manipulation capabilities already expressed in visual thought but not reliably realized by the supervised executor. We further examine the contributions of plan conditioning and dense video rewards in \Cref{sec:rl_results}.

\subsubsection{Robustness to Scene Randomization}
\label{sec:robotwin_results}

We evaluate whether the visual generalization of a pretrained video foundation model can be retained when grounded in robot control. On RoboTwin~2.0, VTA is trained on clean scenes and achieves 83.80\% success across 50 tasks under the Clean-to-Random (C2R) protocol, only 2.56 percentage points below its clean-scene performance of 86.36\% (\Cref{tab:robotwin_main}). In contrast, PatchWAM \citep{wang2026patchwam} achieves 91.56\% on clean scenes but drops to 66.72\% under randomization. VTA also surpasses Qwen-RobotManip-Context \citep{yuan2026qwenrobotmanip}, a strong C2R baseline in our comparison, by 14.40 percentage points. These results suggest that the strong appearance generalization of general-purpose video foundation models can be transferred to robot manipulation through embodiment-specific action grounding. Detailed per-task results are provided in \Cref{app:robotwin_details}.%
\subsection{Real-World Benchmark}
\label{sec:real_transfer}

We evaluate VTA's generalization to unseen real-world manipulation tasks following limited embodiment-specific adaptation. The benchmark comprises five tasks---Cube2Cup, Cover Cube, Cup2Basket, General PnP, and Obstacle---none of which are included in the adaptation task set. These tasks test instruction following across object selection, interaction roles, placement configurations, and approach trajectories. We compare VTA with $\pi_{0.5}$ \citep{black2025pi05}, Fast-WAM \citep{yuan2026fastwam}, and Astra direct control. Given Astra's substantially longer execution time, we conduct 5 trials per task for Astra and 20 trials per task for all other methods.

\paragraph{Task generalization and execution efficiency}
VTA achieves a mean success rate of 81\% across the five unseen tasks, substantially outperforming $\pi_{0.5}$ (14\%) and Fast-WAM (4\%) (\Cref{tab:real_transfer}). Astra direct control achieves a slightly higher success rate of 84\%, but requires approximately 15 minutes per task. VTA achieves comparable success with an average completion time of only 25 seconds, yielding a $\sim$36$\times$ speedup. These results highlight the effectiveness of decoupling visual planning from feedback control, enabling strong task generalization without incurring the inference cost of direct foundation-model control.

\paragraph{Fine-grained instruction following and physical execution}
The five unseen tasks require generalization beyond familiar object--action associations. Cube2Cup and Cover Cube involve similar objects but reverse their interaction roles, with VTA achieving 90\% and 60\% success, respectively. Cup2Basket and General PnP further test instruction-conditioned placement and object selection, reaching 65\% and 95\% success (\Cref{fig:transfer}(a--d)). Beyond specifying objects and desired outcomes, Obstacle requires the robot to follow an instructed approach trajectory around or over an obstacle. VTA succeeds in 19 of 20 trials (95\%), compared with 3 of 5 trials (60\%) for Astra and zero successes for both $\pi_{0.5}$ and Fast-WAM (\Cref{fig:transfer}(e)). Failed Astra rollouts frequently involve repeated attempts, joint-limit violations, and eventual timeouts, illustrating the difficulty of translating semantic reasoning into reliable motor control. These results highlight VTA's ability to follow instructions that specify not only the desired outcome of manipulation but also how the interaction should be performed.%
\subsection{Preserving and Grounding Visual Thought}
\label{sec:design_analysis}

Following our evaluation of video priors and robot generalization, we now examine how VTA preserves these priors during visual planning and grounds them in efficient closed-loop control.

\subsubsection{Preserving Dependencies Across Manipulation Phases}
\label{sec:boundary_ablation}

We investigate how planning granularity affects video instruction following (IF) and robot execution. On General Pickup, replacing fixed-length planning windows with a complete pickup event increases IF from 38\% to 93\% and task success from 12\% to 27\% (\Cref{tab:boundary_ablation}). All configurations generate individual segments non-autoregressively, conditioned on the current observation. These results suggest that imposing fixed-length planning windows can compromise the instruction-following capabilities of pretrained video models.

\begin{table}[!t]
\centering
\caption{\textbf{Planning granularity on General Pickup.} Arrows denote replanning between semantic events. IF measures video instruction following, and SR measures task success.}
\label{tab:boundary_ablation}
\begin{tabular}{lrr}
\toprule
Planning sequence & IF (\%) $\uparrow$ & SR (\%) $\uparrow$ \\
\midrule
Fixed-length windows & 38 & 12 \\
Pre-grasp $\rightarrow$ Grasp $\rightarrow$ Lift & 93 & 17 \\
Grasp $\rightarrow$ Lift & 93 & 25 \\
\rowcolor{vtatable}
Complete pickup & 93 & \textbf{27} \\
\bottomrule
\end{tabular}
\end{table}

Semantic alignment alone, however, is insufficient to determine appropriate planning boundaries. Decomposing pickup into pre-grasp, grasp, and lift preserves the same 93\% IF but reduces execution success to 17\%, while separating grasp and lift yields 25\%. In observed fixed-window failures, replanning near gripper closure produces repeated closing motions that disturb the object. These findings highlight two complementary roles of complete-event visual thought: preserving pretrained instruction-following capabilities and maintaining coherence across physically coupled manipulation phases. Semantic planning should therefore preserve dependencies within an interaction rather than decompose it into the finest possible semantic units.

\subsubsection{Grounding Visual Thought for Closed-Loop Control}
\label{sec:execution_conditioning}

\paragraph{Complementary roles of visual planning and live feedback}
On RoboDojo-Open, a VLA-only policy achieves 0.88\% mean success. Open-loop execution of IDM-decoded actions increases success to 3.88\%, while conditioning the VLA on IDM memory without live observations achieves 5.75\%. Combining plan memory with live feedback further improves success to 7.00\% before RL (\Cref{tab:execution_conditioning}). These results highlight the complementary roles of planning and feedback: visual thought specifies the intended interaction, while live observations allow the executor to adapt its actions to the evolving physical state.

\begin{table}[t]
\centering
\caption{
    \textbf{Ablation of visual thought grounding on RoboDojo-Open.}
We report the mean task success rate (\%) across eight tasks and the success rate on General Pickup.
Open-loop IDM directly executes decoded actions. The plan-only VLA conditions on IDM memory without live observations. All other VLA variants use live observations.
Stop-gradient prevents gradients from the VLA action loss from propagating into the IDM.
}
\label{tab:execution_conditioning}
\fitwidth{%
\begin{tabular}{lrr}
\toprule
Condition & Open mean & Pickup \\
\midrule
VLA-only & 0.88 & 5 \\
IDM open loop & 3.88 & 16 \\
IDM memory, no live observations & 5.75 & -- \\
\midrule
Dense video KV & 6.88 & 25 \\
Gist tokens & 5.25 & 23 \\
Decoded IDM actions as input & 4.25 & 18 \\
IDM KV, stop-gradient & 4.88 & 22 \\
\rowcolor{vtatable}
IDM KV, joint training (VTA) & \textbf{7.00} & \textbf{27} \\
\bottomrule
\end{tabular}}
\end{table}

\paragraph{Compact, action-grounded plan memory}
Jointly trained layer-wise IDM memory outperforms decoded IDM actions (4.25\%) and gist tokens inspired by MemoryWAM \citep{yang2026memorywam} (5.25\%), while achieving comparable performance to dense video KV conditioning (7.00\% vs.\ 6.88\%). On General Pickup, success rates are 18\% with decoded IDM actions, 23\% with gist tokens, 27\% with jointly trained layer-wise IDM memory, and 25\% with dense video KV (\Cref{tab:execution_conditioning}). Despite its compactness, IDM memory preserves the execution utility of dense video representations while reducing the cost of repeated feedback inference.

Specifically, IDM memory reduces the KV cache size by approximately $89\times$ (10.510 to 0.118\,GB) and expert-only inference latency by $3.89\times$ (105.0 to 27.0\,ms), approaching inference without visual conditioning (25.8\,ms). This enables frequent plan-conditioned feedback without repeatedly processing dense video features. A detailed runtime analysis is provided in \Cref{sec:efficiency}.

\paragraph{Grounding plan memory through joint training}
To examine the role of feedback supervision in learning plan memory, we block gradients from the VLA action loss at the IDM--VLA interface while retaining the IDM's action reconstruction objective. Blocking these gradients reduces mean success from 7.00\% to 4.88\% and General Pickup success from 27\% to 22\%. This suggests that feedback supervision shapes the memory toward downstream control rather than motion reconstruction alone.
The improvements from joint training are concentrated in Align Blocks, Solve Equation, and General Pickup, all of which already exhibit successful rollouts under stop-gradient training. The other five tasks remain unsolved (\Cref{tab:execution_conditioning_full}). Joint optimization thus appears to primarily improve the reliability of plan-conditioned execution within this supervised training regime.
\subsection{Fine-Grained Instruction Following}
\label{sec:behavior_control}

\begin{figure*}[t]
\centering
\leavevmode\vbox{\offinterlineskip
  \hbox{\includegraphics[width=\linewidth,trim=0 1465bp 0 114bp,clip]{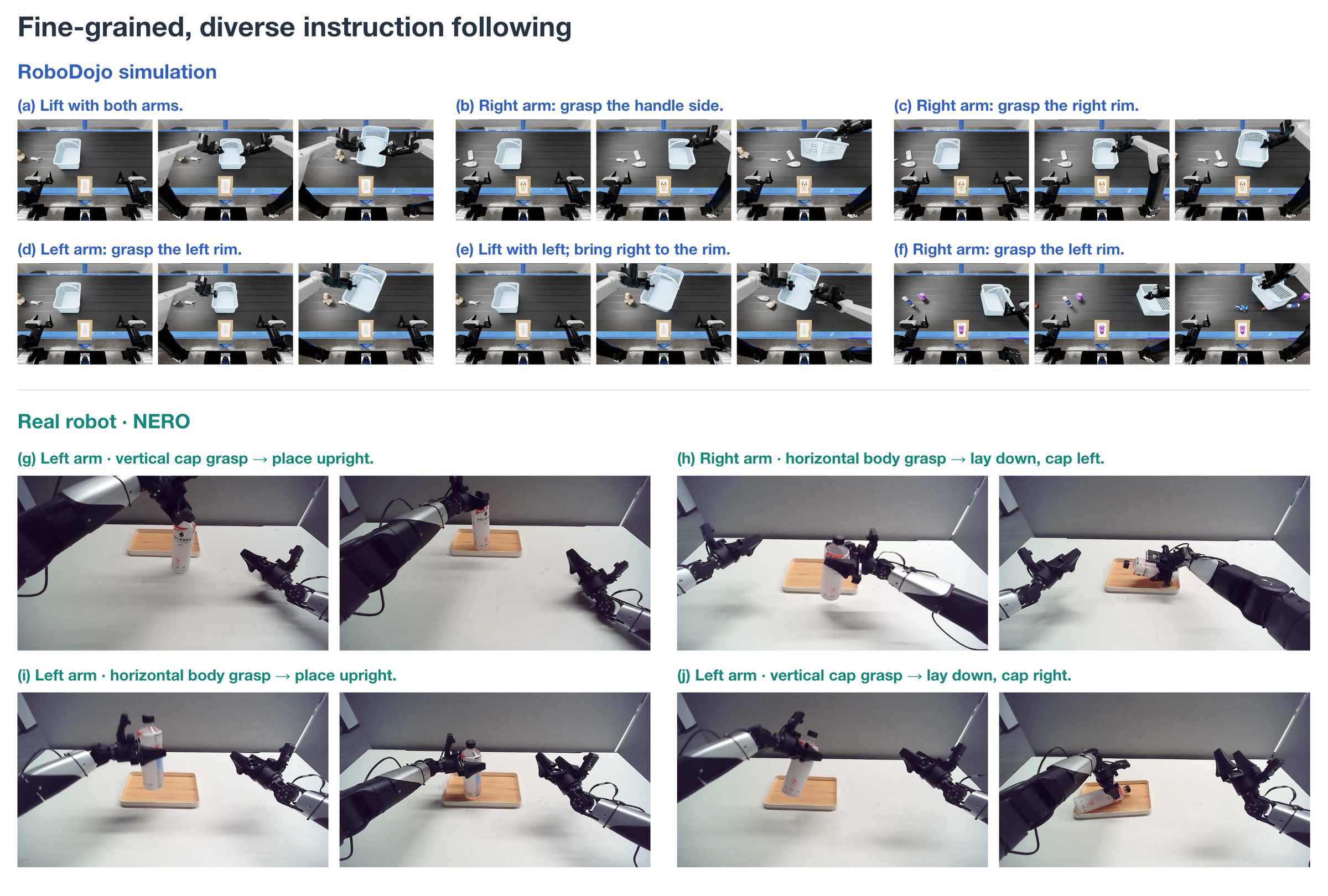}}%
  \hbox{\includegraphics[width=\linewidth,trim=0 1211bp 0 171bp,clip]{src/diversity.png}}%
  \hbox{\includegraphics[width=\linewidth,trim=0 948bp 0 428bp,clip]{src/diversity.png}}%
  \hbox{\includegraphics[width=\linewidth,trim=0 907bp 0 696bp,clip]{src/diversity.png}}%
  \hbox{\includegraphics[width=\linewidth,trim=0 434bp 0 737bp,clip]{src/diversity.png}}%
  \hbox{\includegraphics[width=\linewidth,trim=0 52bp 0 1199bp,clip]{src/diversity.png}}%
}

\caption{
    \textbf{Fine-grained instruction following through visual thought.}
\textbf{(a--f)} RoboDojo examples illustrate instruction-dependent arm selection, grasp strategies, and bimanual coordination for a shared manipulation goal.
\textbf{(g--j)} Real-world examples demonstrate distinct grasp configurations and placement orientations for the same object under different instructions.
These examples highlight VTA's ability to follow instructions specifying not only what to accomplish but also how to accomplish it.
}

\label{fig:diversity}
\end{figure*}

A manipulation goal does not uniquely determine how it should be achieved. We examine whether the behavioral knowledge inherited from video pretraining enables VTA to realize distinct manipulation strategies under fine-grained language constraints.

As illustrated in \Cref{fig:diversity}, VTA realizes diverse manipulation strategies within the same scene. In RoboDojo, different instructions specify alternative grasp locations and bimanual coordination strategies for a shared basket-lifting goal. On NERO, varying the instruction yields different arm choices, grasp locations, and placement orientations for the same bottle. For example, upright placement can be achieved through either a vertical cap grasp or a horizontal body grasp, while horizontal placement allows further control over the cap direction.

These examples highlight VTA's controllability beyond goal-level task completion. By explicitly representing intermediate motions and object interactions, visual thought enables fine-grained control over how a manipulation task is performed, even when different strategies lead to the same final state.

\subsection{Multimodal In-Context Learning}
\label{sec:icl_results}

\begin{figure*}[t]
\centering
\leavevmode\vbox{\offinterlineskip
  \hbox{\includegraphics[width=\linewidth,trim=0 862bp 0 152bp,clip]{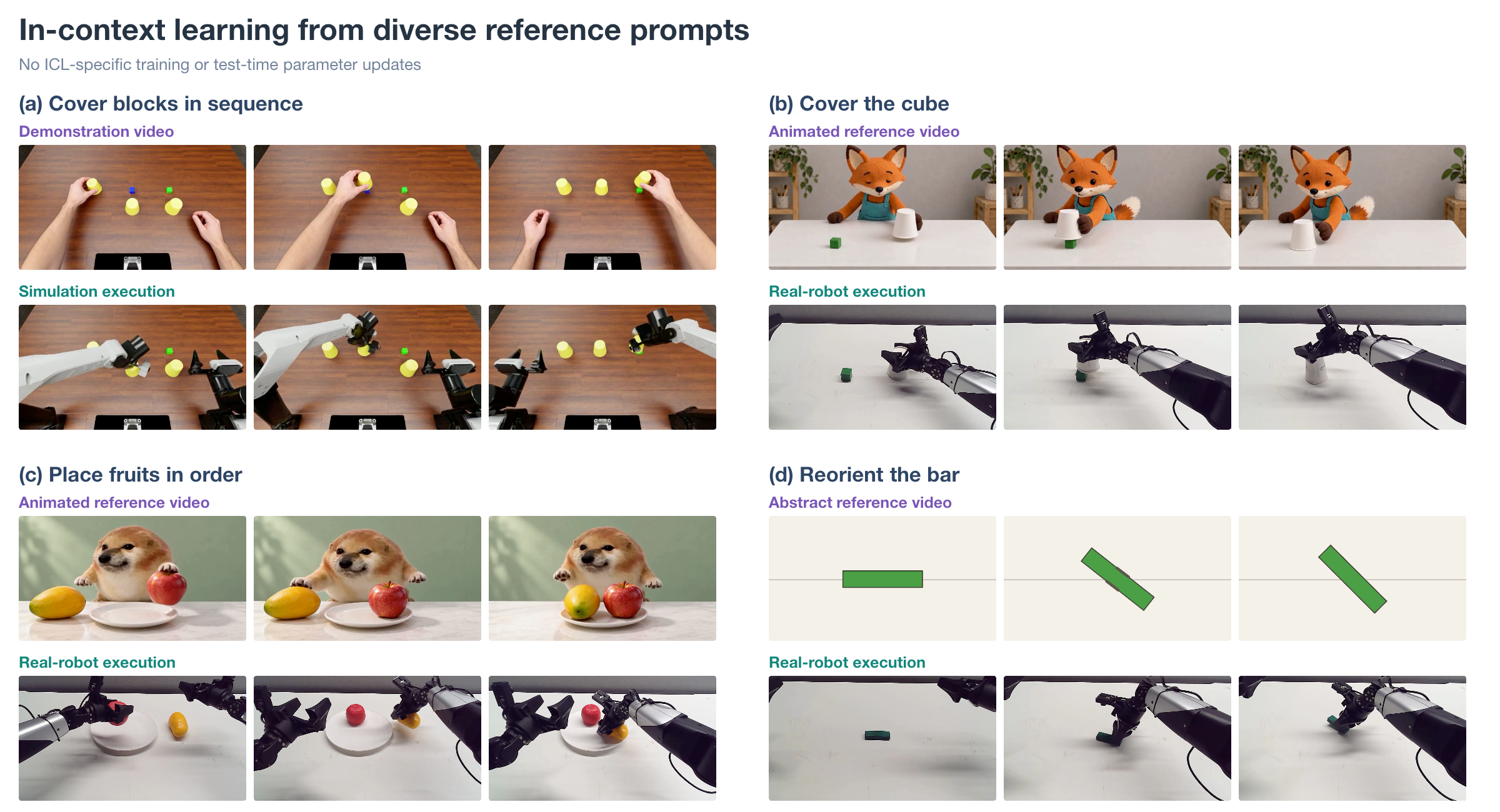}}%
  \hbox{\includegraphics[width=\linewidth,trim=0 602bp 0 449bp,clip]{src/icl.png}}%
  \hbox{\includegraphics[width=\linewidth,trim=0 268bp 0 736bp,clip]{src/icl.png}}%
  \hbox{\includegraphics[width=\linewidth,trim=0 18bp 0 1043bp,clip]{src/icl.png}}%
}

\caption{
    \textbf{Multimodal in-context learning through visual thought.}
VTA interprets diverse references, including demonstration videos, animated agents, and abstract motion cues, to specify object interactions, temporal order, and orientation changes. By translating these references into visual thought within the robot's current scene, VTA inherits the in-context learning capabilities of its pretrained video model without ICL-specific training or test-time adaptation.
}

\label{fig:icl}
\end{figure*}

Beyond fine-grained language-conditioned manipulation, we investigate whether capabilities acquired during video pretraining can extend the modalities through which robots receive behavioral instructions. VTA inherits multimodal in-context learning from its pretrained video foundation model without ICL-specific robot training (\Cref{sec:icl_method}).

As illustrated in \Cref{fig:icl,fig:teaser}, animated references specify spatial relationships and fruit-placement order, abstract bar animations convey orientation changes, and demonstration videos communicate sequential manipulation strategies. Real-world examples further illustrate reference-guided pouring and cube placement.

Crucially, the execution policy does not need to learn how to interpret each reference modality. Instead, the video expert interprets multimodal references and generates visual thought grounded in the robot's current scene, which is then executed through the same IDM-VLA interface. This illustrates how capabilities acquired during video pretraining can extend robot manipulation beyond the supervision provided by robot demonstrations.
\subsection{Execution Efficiency of Compiled Action Memory}
\label{sec:efficiency}

\begin{table}[t]
\centering
\caption{\textbf{KV cache size and VLA inference latency under different conditioning settings.} We profile the same VLA expert across different visual conditioning settings, accounting for text tokens in both token counts and cache sizes. Inference latency excludes image encoding, with Rate defined as its reciprocal. For computational profiling, dense video KV is represented by synthetic tensors.}
\label{tab:efficiency}
\fitwidth{%
\begin{tabular}{lrrrr}
\toprule
Execution context & Tokens & Cache (GB) & Forward (ms) & Rate (Hz) \\
\midrule
Raw video KV & 7,331 & 10.510 & 105.0 & 9.52 \\
No visual thought & 431 & 0.088 & 25.8 & 38.7 \\
\rowcolor{vtatable}
Layer-wise IDM KV (ours) & 575 & 0.118 & 27.0 & 37.0 \\
\bottomrule
\end{tabular}}
\end{table}

\begin{figure*}[!t]
    \centering
    \includegraphics[width=\linewidth,trim=0 6.9bp 0 7.9bp,clip]{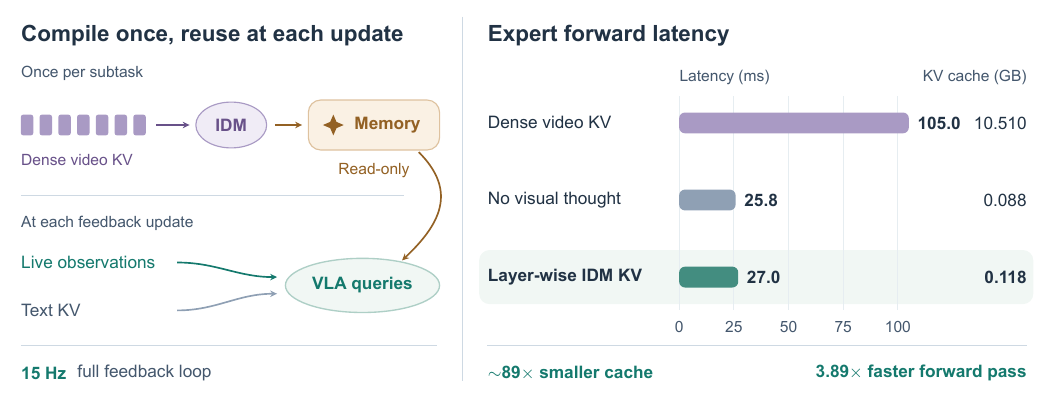}
    
\caption{
    \textbf{Compiled visual thought enables efficient feedback control.}
By compiling dense video KV into compact, action-grounded IDM memory, VTA retains event-level visual guidance while reducing KV cache size by $\sim$$89\times$ and VLA inference latency by $3.9\times$, approaching the inference cost without plan conditioning. Dense video KV is profiled using synthetic tensors, while the complete feedback loop, including observation encoding, operates at 15\,Hz.
}

    \label{fig:efficiency}
\end{figure*}

\begin{table*}[t]
\centering

\caption{
    \textbf{Reinforcement learning with visual-thought supervision.}
We report task success rates (\%) across eight RoboDojo-Open tasks for open-loop execution, supervised policies, and PPO-refined policies. To assess the contribution of dense visual supervision, both VTA PPO variants follow the same training budget, with task-only VTA using binary task-completion rewards and full VTA additionally incorporating video-similarity rewards derived from visual thought.
}

\label{tab:sparse_rl}
\fitwidth{\begin{tabular}{lrrrr>{\columncolor{vtatable}}r}
\toprule
Task & WAM open loop & VTA w/o RL & \shortstack{VLA-only PPO} & VTA task-only & VTA \\
\midrule
Align Blocks & 10 & 23 & 0 & 52 & 67 \\
Solve Equation & 5 & 6 & 4 & 48 & 54 \\
Stack by Language & 0 & 0 & 0 & 18 & 23 \\
General Pickup & 16 & 27 & 9 & 66 & 77 \\
Classify by Language & 0 & 0 & 0 & 23 & 31 \\
Conveyor by Image & 0 & 0 & 0 & 0 & 0 \\
Store Tools & 0 & 0 & 0 & 0 & 0 \\
Pour by Language & 0 & 0 & 0 & 0 & 0 \\
\midrule
Eight-task mean & 3.88 & 7.00 & 1.63 & 25.88 & \textbf{31.50} \\
\bottomrule
\end{tabular}}
\end{table*}

Event-level visual planning requires reasoning over extended temporal horizons, whereas closed-loop execution demands frequent action updates. Attending to dense video features at every feedback decision increases the recurring cost of closed-loop control. We compare the same VLA expert under three conditioning settings: dense video KV, compact IDM memory, and no visual-thought context (\Cref{tab:efficiency} and \Cref{fig:efficiency}). Replacing dense video KV with IDM memory reduces the KV cache size from 10.510 to 0.118\,GB ($\sim$89$\times$) and VLA forward latency (excluding observation encoding) from 105.0 to 27.0\,ms ($3.89\times$ speedup), approaching the latency without visual-thought conditioning (25.8\,ms). Dense video KV is profiled using synthetic tensors under the same measurement protocol.

By compiling each visual plan once and reusing the resulting memory across successive feedback decisions, VTA amortizes the computational cost of visual conditioning over the execution of an entire semantic event. During execution within an event, the complete feedback loop, including observation encoding, runs at 15\,Hz, while video generation ($\sim$6\,s) and IDM compilation ($\sim$200\,ms) are performed only at semantic boundaries (\Cref{app:latency}). This separation allows the temporal scope of visual planning to be determined by the semantics of the intended interaction rather than the frequency required for physical control.%
\subsection{Policy Learning from Visual Thought}
\label{sec:learning_results}

Visual thought provides a behavioral reference for robot execution. We investigate whether the behaviors expressed in visual thought can also shape robot policies during training through two complementary approaches: refining the executor with dense video rewards and training a standalone policy with synthetic demonstrations.

\subsubsection{Reinforcement Learning with Dense Video Rewards}
\label{sec:rl_results}
The execution gap in \Cref{sec:backbone_transfer} raises the question of whether the executor can learn to realize behaviors already expressed in visual thought. We refine the VLA expert while keeping the video expert and IDM frozen. Starting from 7.00\% mean success after supervised training, RL with binary task-completion rewards improves success to 25.88\% (\Cref{tab:sparse_rl}). Adding dense video-similarity rewards increases mean success to 31.50\%, a gain of 5.62 percentage points under the same training budget. Video guidance improves success on all five tasks where task-only RL achieves nonzero success, while Conveyor, Store Tools, and Pour remain unsolved.

The improvements achieved with the video expert and IDM frozen indicate that the execution gap can be narrowed through executor learning alone. The additional gains from dense video rewards demonstrate the utility of visual thought as a source of supervision for this refinement.

\Cref{fig:execution_cases} illustrates what dense rewards can measure before task completion. In the unsuccessful rollout, off-center finger closure prevents the robot from securing the division-symbol disk, resulting in zero task-completion reward. Video similarity can register differences in grasp alignment and object motion even when two attempts both receive zero task reward. In the rollout shown after video-guided refinement, the gripper secures the disk with a centered grasp and places it on the target mat to complete $8\div2=4$.

\subsubsection{Offline Policy Training with Synthetic Demonstrations}
\label{sec:data_engine}

\begin{table}[!t]
\centering
\caption{\textbf{Offline policy learning with synthetic demonstrations.} Task success (\%) before and after supervised fine-tuning on 760 retained synthetic video--action trajectories. The downstream policy was evaluated on five tasks with 25 trials per task and runs without the video planner or IDM. Gain is the difference in percentage points.}
\label{tab:synthetic_task_results}
\footnotesize
\setlength{\tabcolsep}{4pt}
\begin{tabular}{lrrr}
\toprule
Task & \shortstack[r]{Without\\generated data} & \shortstack[r]{With\\generated data} & Gain (pp) \\
\midrule
Cardboard disposal & 4 & 100 & +96 \\
Cup beside coaster & 4 & 100 & +96 \\
Lay bottle horizontally & 0 & 76 & +76 \\
Toast insertion & 0 & 32 & +32 \\
Seasonings into basket & 32 & 72 & +40 \\
\midrule
\textbf{Five-task mean} & 8.0 & \textbf{76.0} & +68.0 \\
\bottomrule
\end{tabular}
\end{table}

Can the behavioral knowledge expressed in visual thought be internalized by a standalone policy that no longer requires visual planning at deployment? VTA generates visual trajectories and uses the IDM to decode temporally aligned robot actions, yielding synthetic video--action demonstrations.

To construct the training corpus, we sample 200 initial frames from test scenes and use a VLM to propose five manipulation instructions per frame, yielding 1,000 candidate videos. A second VLM filters out blurred or instruction-inconsistent generations, leaving 760 video--action trajectories for supervised fine-tuning of a separate VLA. Synthesis uses language instructions and the initial frames, with no additional robot interaction.

As reported in \Cref{tab:synthetic_task_results}, fine-tuning with synthetic demonstrations raises the downstream policy's mean success from 8.0\% to 76.0\% across five tasks, with 25 trials per task. Horizontal bottle placement and toast insertion improve from zero to 76\% and 32\%, respectively, while disposal and cup relocation reach 100\%. The downstream policy executes these tasks without the video expert or IDM at deployment.

These results demonstrate that behaviors expressed in visual thought can be transferred to a standalone robot policy through synthetic supervision. Generating action-labeled demonstrations from pretrained video priors offers a potential route to expanding the behavioral coverage of robot training data without collecting a physical trajectory for each intended behavior.

\section{Discussion and Limitations}
\label{sec:deployment}

\paragraph{Pairing agentic planning with fast execution}
Despite comparable real-world success, the substantial difference in execution time between Astra and VTA (\Cref{tab:real_transfer}) highlights the value of separating high-level reasoning from physical control. Loosely analogous to System~2 and System~1, VTA combines deliberate, event-level visual planning with fast, observation-conditioned execution. This separation allows computationally intensive reasoning to guide manipulation without imposing its inference cost on every feedback decision. Extending this paradigm to dexterous manipulation requiring precise tactile feedback remains an open challenge.

\paragraph{Video as a representation of manipulation intent}
Complementary to language, affordance maps, and waypoints \citep{huang2023voxposer,zawalski2024ecot}, video jointly represents motion, object interactions, and resulting state changes. However, it does not fully specify contact forces, friction, or occluded physical states. The executor must therefore preserve instruction-relevant constraints while adapting incidental details to physical conditions, rather than rigidly reproducing imagined trajectories. Moreover, how model architecture, scale, and pretraining data contribute to the transferability of video priors remains to be disentangled (\Cref{fig:backbone_transfer}).

\paragraph{Semantic planning and progress-aware execution}
Our planning granularity study (\Cref{tab:boundary_ablation}) suggests that semantic decomposition should respect physical dependencies between manipulation phases. Although VTA plans complete semantic events, their execution durations are currently determined by IDM-decoded action sequences (\Cref{app:boundaries}). Progress-aware execution could instead advance subtasks upon completion or trigger replanning when interactions stall, preserving event-level coherence while adapting execution timing to physical feedback.

\paragraph{From imagining interactions to acquiring physical skills}
Despite perfect video instruction following on Pour, VTA fails to complete the task even after reinforcement learning (\Cref{fig:backbone_transfer} and \Cref{tab:sparse_rl}). This illustrates that visual knowledge cannot substitute for the motor proficiency required for physical execution. Targeted demonstrations and interaction-driven learning may help address this limitation. More broadly, this raises an open question: \emph{which manipulation capabilities can be acquired through visual observation, and which require direct physical interaction?}%

\section{Conclusion}
\label{sec:conclusion}

We introduced Visual Thought Action (VTA), an agentic framework that grounds pretrained video knowledge in robot manipulation through \emph{visual thought}, a representation of both what to accomplish and how to accomplish it. By organizing visual planning around complete semantic events and compiling them into compact, action-grounded memory, VTA decouples the semantic horizon of planning from the frequency of physical control, enabling efficient closed-loop execution.
Beyond execution, visual thought supports multimodal in-context learning and provides reusable supervision for reinforcement learning and data generation. Our findings suggest a promising division of learning: broad manipulation knowledge can be acquired through video pretraining, while embodiment-specific adaptation and physical interaction develop the motor skills needed to realize it.

\clearpage
\bibliographystyle{plainnat}
\bibliography{main}

\clearpage
\appendix

\renewcommand{\thesubsubsection}{\thesubsection.\arabic{subsubsection}}
\crefalias{subsection}{appendixsection}
\crefalias{subsubsection}{appendixsection}

\setcounter{topnumber}{3}
\setcounter{totalnumber}{3}
\setcounter{dbltopnumber}{3}
\renewcommand{\topfraction}{0.90}
\renewcommand{\dbltopfraction}{0.90}
\renewcommand{\textfraction}{0.10}

\makeatletter
\setlength{\@fptop}{0pt}
\setlength{\@fpsep}{\floatsep}
\setlength{\@dblfptop}{0pt}
\setlength{\@dblfpsep}{\dblfloatsep}
\makeatother

\subsection{Implementation and Training Details}
\label{app:implementation}

\subsubsection{Model Architecture and Attention}
\label{app:expert_interface}

VTA adopts the MiniMax H3 FL2VA checkpoint as its video backbone \citep{minimax2026h3}. \Cref{tab:architecture_config} summarizes the architectural configurations of the three experts and the video adapters. The IDM and VLA use feed-forward dimensions of 3072 and 5120, respectively, with an attention head dimension of 128. The IDM accesses video keys after QK normalization and 3D rotary positional encoding, together with unrotated values. The frozen video-to-IDM interface reconciles differences in head counts through parameter-free grouped head reduction.

\begin{table*}[t]
\centering
\caption{\textbf{Architecture of the video generator and robot experts.} The components share a layer-aligned memory interface while using different hidden widths and attention-head counts. Trainable LoRA parameters are reported separately from the frozen video backbone.}
\label{tab:architecture_config}
\begin{tabular}{lrrrr}
\toprule
Component & Layers & Width & Heads & Params \\
\midrule
H3-FL2VA video generator & 50 & 5376 & 56 & $\sim$33B \\
Video LoRA (rank 256)~\citep{hu2021lora} & 52 & -- & -- & 0.525B \\
IDM & 50 & 1024 & 8 & 0.682B \\
VLA expert (2B) & 50 & 2048 & 8 & $\sim$2B \\
\bottomrule
\end{tabular}
\end{table*}

The experts maintain separate hidden states and exchange information through layer-aligned attention. At layer $j$, the receiving expert $e$ constructs queries $Q_e$ and local key--value pairs $(K_e,V_e)$, attending jointly to its local tokens and the upstream context $(K_u,V_u)$:
\begin{equation}
 \begin{aligned}
 \operatorname{Attn}^{(j)}_e &=
 \operatorname{softmax}\!\left(
 \frac{Q_e[K_e;P^K_e(K_u)]^\top}{\sqrt{d_h}}+B_e
 \right)\\
 &\quad{}\cdot[V_e;P^V_e(V_u)],
 \end{aligned}
 \label{eq:mot_attention}
\end{equation}
where $d_h$ denotes the attention head dimension of the receiving expert, and $P^K_e$ and $P^V_e$ align the upstream key and value heads with those of the receiving expert. The keys are normalized where required. The notation $[\cdot;\cdot]$ denotes concatenation along the token dimension. The attention mask $B_e$ takes values of zero for visible tokens and $-\infty$ otherwise. Through this interface, the IDM attends to video context, while the VLA attends to retained text tokens and compiled IDM memory.

At feedback decision $n$, a visual encoder processes observations from the ego camera and two wrist cameras. Spatial rotary coordinates encode patch positions and camera layout, while temporal coordinates align observation tokens and action queries with the IDM plan. IDM queries are positioned at their corresponding video transitions. Let $T$ denote the text tokens, $M_k$ the compiled IDM memory for event $k$, and $O_n$ and $A_n$ the observation tokens and action queries at decision $n$, respectively. The VLA follows the visibility rules
\begin{equation}
\begin{aligned}
    \mathcal K(O_n)&=T\cup\bigcup_{i\leq n}O_i,\\
    \mathcal K(A_n)&=T\cup M_k\cup\bigcup_{i\leq n}(O_i\cup A_i).
\end{aligned}
\label{eq:attention_key_sets}
\end{equation}
As summarized in \Cref{tab:attention_mask}, observation tokens attend to text and causal observation history, whereas action queries additionally access the complete plan memory and action-query history. At each decision, action queries are processed in parallel using learned query embeddings augmented with measured-state embeddings, with each query predicting one action row. Attention across independently packed training sequences is masked. During inference, both streams reuse the fixed text context, while the action stream additionally reuses the compiled IDM memory.

\begin{table*}[t]
\centering
\caption{\textbf{Attention visibility during feedback execution.} Rows denote query groups and columns denote their available context. Check marks allow attention and crosses block it. Current action queries form a parallel chunk; past actions refer to cached hidden states.}
\label{tab:attention_mask}
\fitwidth{%
\begin{tabular}{lccccccc}
\toprule
Queries & Text & IDM KV & Video/keyframe & Current obs & Past obs & Current actions & Past actions \\
\midrule
Observation tokens & $\checkmark$ & $\times$ & $\times$ & $\checkmark$ & $\checkmark$ & $\times$ & $\times$ \\
Action queries & $\checkmark$ & $\checkmark$ & $\times$ & $\checkmark$ & $\checkmark$ & $\checkmark$ & $\checkmark$ \\
\bottomrule
\end{tabular}}
\end{table*}

\subsubsection{Embodiment Adaptation and Supervised Objectives}
\label{app:training}

For RoboDojo-Open, we use approximately 20 hours of official simulation demonstrations. For real-world experiments, we collect a separate dataset comprising 13,000 trajectories recorded from three camera views, totaling approximately 20 hours. These demonstrations are used to adapt the video expert and jointly train the IDM and VLA experts.

Stage I adapts the video expert using rank-256 LoRA applied to the fused QKV and output projections of the 50 main video blocks and two token-refiner blocks. The video training objective in \Cref{eq:video_training} is evaluated exclusively at target video positions, excluding conditioning keyframes and clean history.

Stage II freezes the adapted video expert and jointly optimizes the IDM and VLA according to \Cref{eq:joint_training}. To improve learning from limited embodiment-specific demonstrations, we introduce augmentations that vary both the motion represented in visual thought and its visual appearance.

For RoboDojo, we randomly sample temporal segments from demonstrations and reverse their direction. Video frames, observations, and robot states are temporally aligned along the reversed sequence, with action targets reconstructed from the corresponding robot states. The resulting examples supervise both the IDM and VLA, exposing them to alternative motions within the same scene and encouraging motion-conditioned execution (\Cref{tab:idm_data}). We additionally apply RGB perturbations to training videos while retaining the original action targets, encouraging the IDM to rely on motion and interaction cues that remain consistent under appearance changes. Grouping adjacent blocks within each event varies the temporal prediction span. The VLA is trained on both observation-conditioned and plan-only examples to support plan-conditioned action prediction with or without live feedback.

\paragraph{IDM action reconstruction}
The IDM is supervised to recover demonstrated robot actions from visual trajectories. Following quantile normalization, we compute group-wise Smooth L1 losses over translation, rotation, and gripper coordinates, assigning twice the weight to the gripper group as to either pose group:
\begin{equation}
 \begin{aligned}
 \mathcal L_{\mathrm{IDM}}&=
 \frac{\sum_g w_g\,\operatorname{mean}_{i,\,d\in g}
 H_{0.1}(\hat a^{\mathrm{IDM}}_{i,d}-\bar a^{\mathrm{IDM}}_{i,d})}
 {\sum_g w_g},\\
 (w_g)_g&=(1,1,2),
 \end{aligned}
 \label{eq:idm_training}
\end{equation}
where $i$ indexes action steps, $d$ indexes action coordinates within group $g$, and $H_{0.1}$ denotes the Smooth L1 loss with a transition point of $0.1$.

\paragraph{VLA action prediction}
The VLA is optimized to predict action chunks conditioned on plan memory and current observations, with execution anchored to the measured robot state. Actions are normalized according to their physical bounds. Given a predicted action chunk $\mu_\psi$ and its corresponding demonstration targets $\bar a$, the training objective is
\begin{equation}
\begin{split}
 \mathcal L_{\mathrm{act}}(\phi,\psi)={}&\mathcal L_{\mathrm{Huber}}(\mu_\psi,\bar a)
 +\lambda_v\mathcal L_{\Delta}(\mu_\psi,\bar a)\\
 &+\lambda_a\mathcal L_{\Delta^2}(\mu_\psi,\bar a)
 +\lambda_b\mathcal L_{\mathrm{boundary}}.
\end{split}
\label{eq:action_loss}
\end{equation}
The Huber term supervises individual action predictions, while the first- and second-order difference terms constrain their temporal variation within each chunk. The boundary term anchors the predicted chunk to the measured robot state by penalizing first-step displacement exceeding that of the demonstration.

\paragraph{Joint IDM--VLA optimization}
While action reconstruction supervises the IDM decoder, its intermediate memory must also support downstream feedback control. We therefore propagate gradients from the VLA action-prediction objective through the compiled plan memory into the IDM (\Cref{eq:plan_gradient}). This joint objective shapes the memory according to both motion reconstruction and downstream action prediction, encouraging a representation suited to observation-conditioned execution.

\subsubsection{Executor Reinforcement Learning}
\label{app:ppo_details}

During reinforcement learning, PPO updates the VLA actor while keeping the video planner, IDM, and visual encoder frozen. At each feedback decision, the VLA predicts an entire action chunk in parallel and jointly samples its actions, executing only the first $p_n$ action rows. The probability ratio in \Cref{eq:ppo} evaluates the current and old policies on the same sampled prefix in normalized command space, conditioned on the same decision context. By the chain rule of probability, the joint log likelihood of the executed prefix can be expressed as
\begin{equation}
 \log\pi_\psi(u_n\mid x_n)
 =\sum_{i=1}^{p_n}\log\pi_\psi(u_{n,i}\mid x_n,u_{n,<i}).
\end{equation}
Generalized advantage estimation (GAE) is applied at the feedback-decision level using the reward accumulated over each executed interval:
\begin{equation}
\begin{aligned}
 \delta_n&=r_n+\gamma(1-d_n)V_\eta(x_{n+1})-V_\eta(x_n),\\
 \hat A_n&=\delta_n+\gamma\lambda(1-d_n)\hat A_{n+1}.
\end{aligned}
\label{eq:rl_gae}
\end{equation}
Here, $V_\eta$ denotes the critic estimating the combined task and video return, $\gamma$ is the decision-level discount factor, $\lambda$ is the GAE trace parameter, and $d_n$ indicates episode termination, preventing bootstrapping from terminal states.

\paragraph{PPO training configuration}
We train the VLA executor for 100 PPO iterations using 256 parallel simulation environments and an actor learning rate of $10^{-6}$. For the task-plus-video reward, we set the video reward weight to $\alpha=0.2$. We use a discount factor of $\gamma=1$, a GAE parameter of $\lambda=0.95$, and a PPO clipping threshold of $\varepsilon=0.2$. Gaussian exploration uses a standard deviation of $0.03$ in normalized action space.
\subsection{Planning and Execution}
\label{app:runtime_resources}

\subsubsection{Event Segmentation and Runtime Scheduling}
\label{app:boundaries}

During training, we adapt the video expert on clips depicting complete interactions to preserve dependencies across manipulation phases. Long robot demonstrations are segmented at semantic boundaries using Seed2.0 Pro \citep{seed2026seed2}, while shorter demonstrations are retained in their entirety. When grouping adjacent blocks within an event, we preserve their temporal coordinates to maintain alignment between video frames and recorded actions.

At inference, visual planning is performed once per semantic subtask, with the resulting plan reused across successive feedback decisions. Conditioned on the task instruction, current observation, and episode history, the agentic planner determines the next subtask and its video generation horizon (\Cref{eq:agent_planner}). The IDM then compiles the generated video into plan memory and decodes $N_k$ action rows, which determine the execution budget for event $k$. Rather than directly executing these decoded actions, the VLA predicts control actions conditioned on the compiled memory and live observations. Upon reaching the execution budget, the planner reassesses the updated scene and determines the next subtask if the overall task remains incomplete.

\subsubsection{Latency Measurement Protocol}
\label{app:latency}

We distinguish event-level planning latency from the recurring cost of feedback execution. At each planning boundary, the video expert generates a 360p video plan using five denoising steps. Between planning boundaries, the feedback loop operates at 15\,Hz, including observation encoding and VLA action prediction.

To quantify the computational overhead of different conditioning representations, we separately profile VLA inference under dense video KV, compact IDM memory, and no visual-thought conditioning. The reported inference latency excludes image encoding, while token counts and KV-cache sizes include text tokens. The dense video KV condition is profiled using synthetic tensors under the same measurement protocol.
\begin{table*}[t]
\centering
\caption{\textbf{Per-task execution-conditioning results on RoboDojo-Open.} We report task success rates (\%) for the five plan-conditioning variants in the lower block of \Cref{tab:execution_conditioning}, all with live observations. Average denotes the unweighted mean across eight tasks.}
\label{tab:execution_conditioning_full}
\fitwidth{\begin{tabular}{lrrrrrrrrr}
\toprule
Execution condition & Align & Equation & Stack & Pickup & Class. & Conveyor & Tools & Pour & Average \\
\midrule
Dense video features & 22 & 8 & 0 & 25 & 0 & 0 & 0 & 0 & 6.88 \\
Gist-token memory & 16 & 3 & 0 & 23 & 0 & 0 & 0 & 0 & 5.25 \\
Predicted IDM actions & 11 & 5 & 0 & 18 & 0 & 0 & 0 & 0 & 4.25 \\
Layer-wise IDM memory (stop-gradient) & 13 & 4 & 0 & 22 & 0 & 0 & 0 & 0 & 4.88 \\
\rowcolor{vtatable}
Layer-wise IDM memory (VTA) & 23 & 6 & 0 & 27 & 0 & 0 & 0 & 0 & 7.00 \\
\bottomrule
\end{tabular}}
\end{table*}
\begin{table*}[t]
\centering
\caption{\textbf{IDM reconstruction accuracy across temporal horizons.} All five horizons are evaluated using prefixes of the same 100 trajectories, with video duration including the initial frame and action horizon covering the corresponding target actions. Pose errors are measured against synchronized absolute end-effector targets, while gripper accuracy is computed by thresholding both predictions and targets at 0.5. All metrics are averaged across the two arms within each trajectory and reported as mean $\pm$ sample standard deviation across trajectories.}
\label{tab:idm_accuracy}
\setlength{\tabcolsep}{4pt}
\fitwidth{\begin{tabular}{rrrcccccc}
\toprule
Video duration & Action horizon & Action steps & \multicolumn{2}{c}{Per-step error $\downarrow$} & \multicolumn{2}{c}{Final-step error $\downarrow$} & \multicolumn{2}{c}{Gripper} \\
(s) & (s) & per clip & Trans. (mm) & Rot. (${}^\circ$) & Trans. (mm) & Rot. (${}^\circ$) & MAE $\downarrow$ & Acc. (\%) $\uparrow$ \\
\midrule
3.12 & 3.04 & 76 & $14.11\pm5.67$ & $9.82\pm9.85$ & $18.93\pm11.84$ & $13.71\pm12.43$ & $0.0591\pm0.0586$ & $95.14\pm6.80$ \\
4.48 & 4.40 & 110 & $11.99\pm3.78$ & $7.44\pm5.26$ & $17.79\pm9.85$ & $10.92\pm10.28$ & $0.0364\pm0.0502$ & $97.02\pm6.77$ \\
5.84 & 5.76 & 144 & $10.67\pm3.06$ & $5.71\pm3.04$ & $16.75\pm10.42$ & $9.53\pm8.13$ & $0.0203\pm0.0126$ & $98.60\pm2.25$ \\
7.20 & 7.12 & 178 & $9.79\pm2.68$ & $4.86\pm2.35$ & $13.46\pm7.21$ & $6.70\pm5.04$ & $0.0151\pm0.0059$ & $99.33\pm1.07$ \\
8.56 & 8.48 & 212 & $9.33\pm2.45$ & $4.41\pm1.76$ & $12.57\pm8.15$ & $6.49\pm4.99$ & $0.0127\pm0.0041$ & $99.50\pm0.93$ \\
\bottomrule
\end{tabular}}
\end{table*}
\subsection{Benchmark Protocols and Detailed Results}
\label{app:full_results}

\subsubsection{RoboDojo-Open Evaluation}
\label{app:open_tasks}

On RoboDojo-Open, the agentic planner uses GPT-6 for semantic task decomposition \citep{openai2026gpt6}. We evaluate 100 episodes per task and report both per-task success rates and the unweighted mean across eight tasks.

For the backbone comparison, we evaluate three configurations: the general-purpose BAGEL checkpoint, BAGEL with continued pretraining on approximately 70,000 hours of heterogeneous embodied data, and the general-purpose MiniMax H3 checkpoint. H3 is directly adapted via LoRA without additional embodied pretraining. All three configurations use the same approximately 20 hours of target-embodiment adaptation data and the same VTA execution interface (\Cref{sec:backbone_transfer}).

We assess each backbone using two complementary metrics: video instruction following (IF) and robot task success. For video IF, GPT-6 assigns a binary label indicating whether the generated video satisfies the given instruction, with supplementary human review. Robot task success is measured through simulator rollouts of the VLA conditioned on the corresponding visual plans. Both metrics are reported in \Cref{fig:backbone_transfer}.

\subsubsection{Scene and Task Generalization}
\label{app:robotwin_details}

RoboTwin evaluates robustness to appearance variations. VTA is trained exclusively on clean scenes and evaluated on both clean and randomized scenes, with 100 trials per task under each setting across 50 tasks. Detailed per-task results under scene randomization are provided in \Cref{tab:robotwin_per_task_c2r}, with aggregate results reported in \Cref{tab:robotwin_main}.

The real-world benchmark evaluates generalization to five manipulation tasks excluded from VTA's adaptation task set, without task-specific fine-tuning. Given the substantially longer execution time of Astra direct control, we conduct five trials per task for Astra and 20 trials per task for all other methods (\Cref{tab:real_transfer}). All supervised policies use the same target-embodiment demonstrations. The $\pi_{0.5}$ policy is initialized from its official pretrained checkpoint, whereas the robot-action components of Fast-WAM and VTA are trained from scratch.

In addition to goal-level task completion, Obstacle explicitly evaluates adherence to motion constraints. A rollout is considered successful only if the robot grasps the target object by following the instructed approach trajectory, either over the obstacle or around its front (\Cref{fig:transfer}).
\subsection{Expert Reconstruction and Execution Analyses}
\label{app:expert_evaluation}

\subsubsection{Execution-Conditioning Results}
\label{app:execution_conditioning}

The execution-conditioning study in \Cref{sec:execution_conditioning} examines how different representations of visual thought affect observation-conditioned action prediction. We compare four representations alongside live observations: dense video KV, compressed gist tokens, decoded IDM actions, and layer-wise IDM memory. The first two represent the generated video directly, whereas the latter two incorporate action reconstruction supervision through the IDM.

While \Cref{tab:execution_conditioning} summarizes mean success across eight tasks and the individual result on General Pickup, \Cref{tab:execution_conditioning_full} provides the complete per-task results on RoboDojo-Open. All four representation variants use the data augmentation strategy described in \Cref{app:training}. To assess the contribution of joint training, the stop-gradient variant retains layer-wise IDM memory as the conditioning representation but prevents gradients from the VLA action loss from propagating into the IDM.

\paragraph{Reverse-motion augmentation}
Augmenting the original demonstrations with randomly reversed motion segments during Stage II improves General Pickup success from 21\% to 27\% (\Cref{tab:idm_data}), suggesting that existing demonstrations can provide additional motion supervision without further data collection.

\begin{table}[t]
\centering

\caption{
    \textbf{Reverse augmentation enriches joint IDM-VLA training.}
    We compare General Pickup success rates (\%) using original demonstrations alone and with randomly reversed motion trajectories.
    The reversed trajectories provide additional supervision for both IDM action reconstruction and VLA plan-conditioned execution, expanding motion diversity without collecting new robot demonstrations.
}

\label{tab:idm_data}
\begin{tabular}{lr}
\toprule
Joint training data & Success (\%) $\uparrow$ \\
\midrule
Original demonstrations only & 21 \\
\rowcolor{vtatable}
Original + randomly reversed demonstrations & \textbf{27} \\
\bottomrule
\end{tabular}
\end{table}

\subsubsection{IDM Reconstruction Accuracy}
\label{app:idm_accuracy}

We evaluate the accuracy of IDM action reconstruction from recorded videos across different temporal horizons, independently of video generation and closed-loop execution. Using an IDM checkpoint at training step 6,600, we evaluate five progressively longer video prefixes sharing the same starting point in each of 100 held-out RoboDojo simulation episodes. Each selected episode contains at least six video blocks and 212 valid contiguous action targets, ensuring that all five horizons are evaluated on the same set of episodes. The video and action sampling rates are 12.5 and 25\,Hz, respectively (\Cref{tab:idm_accuracy}).

The frozen H3 backbone extracts layer-wise KV representations from recorded ego-view video latents and text tokens at clean timestep 1, using full attention over the input clip with continuous temporal coordinates. No execution history, additional observations, or measured robot states are provided as inputs. For each arm, the IDM predicts a world-frame target position, a 6D rotation representation, and a gripper command. Ground-truth end-effector poses are obtained by adding the recorded joint deltas to the corresponding joint positions and applying forward kinematics. Predictions are denormalized using checkpoint statistics without clipping, and the predicted rotations are mapped to $SO(3)$ through column-wise Gram--Schmidt orthogonalization.

Let $\hat T_{t+1}=(\hat R_{t+1},\hat p_{t+1})$ denote the predicted absolute target pose and $T_{t+1}$ the corresponding ground-truth pose. With positions expressed in meters, we define translational and rotational distances in millimeters and degrees, respectively:
\begin{equation}
 \begin{aligned}
 d_p(T,T')&=10^3\|p-p'\|_2,\\
 d_R(T,T')&=\frac{180}{\pi}\arccos\!\left[
 \operatorname{clip}\!\left(\frac{\operatorname{tr}(R^\top R')-1}{2},-1,1\right)\right].
 \end{aligned}
 \label{eq:idm_pose_distance}
\end{equation}
For a trajectory containing $N$ action targets, we compute the mean per-step error and final-step error as
\begin{equation}
 \begin{aligned}
 e_{\mathrm{step}}^{q}&=\frac{1}{N}\sum_{t=0}^{N-1}
 d_q(\hat T_{t+1},T_{t+1}),\\
 e_{\mathrm{final}}^{q}&=d_q(\hat T_N,T_N),\quad q\in\{p,R\}.
 \end{aligned}
 \label{eq:idm_accuracy}
\end{equation}
Errors are averaged across the two arms within each trajectory, after which we report the mean and sample standard deviation across trajectories. The same aggregation protocol is applied to gripper mean absolute error on the nominal 0--1 scale and binary gripper-state accuracy using a threshold of 0.5.

\Cref{tab:idm_accuracy} summarizes pose and gripper reconstruction accuracy across the five temporal horizons. From the shortest to the longest clip, mean per-step translation error decreases from 14.11 to 9.33\,mm, while rotation error decreases from $9.82^\circ$ to $4.41^\circ$. Similar improvements are observed in final-step pose errors and gripper reconstruction. These results suggest that longer visual context can provide useful temporal information for inverse dynamics, rather than necessarily making action reconstruction more difficult. We emphasize that these measurements characterize offline reconstruction from complete recorded video clips and do not directly measure action reconstruction from generated videos or closed-loop execution accuracy.

\clearpage
\newsavebox{\robotwincaptionbox}
\newsavebox{\robotwintablebox}
\newsavebox{\robotwinwidthbox}
\newlength{\robotwintableheight}
\begin{table*}[p]
\setbox\robotwincaptionbox=\vbox{%
    \hsize=\linewidth
    \caption{\textbf{RoboTwin~2.0: all 50 tasks under C2R.} Success rates (\%) for clean-only co-training, with 100 trials per task for VTA and the public baselines. Baseline results are from the official leaderboard~\citep{robotwin2026leaderboard}. Bold marks the best result in each row, including ties; the shaded column is VTA.}
    \label{tab:robotwin_per_task_c2r}
}
\setlength{\robotwintableheight}{%
    \dimexpr\textheight-\ht\robotwincaptionbox-\dp\robotwincaptionbox-1pt\relax
}
\centering
\footnotesize
\setlength{\tabcolsep}{7pt}
\renewcommand{\arraystretch}{0.92}
\begin{lrbox}{\robotwintablebox}
\begin{tabular}{lrrrrr>{\columncolor{vtatable}}r}
\toprule
Task & $\pi_{0.5}$ & GigaBrain-0.7 & Fast-WAM & PatchWAM & ME-Dex-1.0 & \textbf{VTA} \\
 & \citep{black2025pi05} & \citep{gigabrain2026gb07} & \citep{yuan2026fastwam} & \citep{wang2026patchwam} & \citep{zhang2026medex} & (ours) \\
\midrule
Adjust Bottle & 77 & 98 & 0 & 73 & 69 & \textbf{100} \\
Beat Block Hammer & 23 & 74 & 0 & 51 & 44 & \textbf{82} \\
Blocks Ranking RGB & 44 & 76 & 0 & \textbf{92} & 72 & 89 \\
Blocks Ranking Size & 21 & 28 & 0 & 50 & \textbf{56} & 54 \\
Click Alarmclock & 50 & 96 & 60 & 77 & \textbf{100} & \textbf{100} \\
Click Bell & 35 & 84 & 7 & 71 & \textbf{100} & \textbf{100} \\
Dump Bin Bigbin & 84 & 66 & 0 & 75 & 75 & \textbf{89} \\
Grab Roller & 97 & \textbf{100} & 2 & 92 & 99 & \textbf{100} \\
Handover Block & 12 & 32 & 0 & 73 & 53 & \textbf{90} \\
Handover Mic & 6 & \textbf{100} & 0 & 61 & 98 & \textbf{100} \\
Hanging Mug & 14 & 36 & 0 & \textbf{55} & 15 & 26 \\
Lift Pot & 35 & 86 & 0 & 69 & 65 & \textbf{100} \\
Move Can Pot & 10 & 82 & 0 & 25 & 14 & \textbf{94} \\
Move Pillbottle Pad & 32 & 58 & 0 & 56 & 60 & \textbf{92} \\
Move Playingcard Away & 65 & 82 & 0 & 96 & 77 & \textbf{100} \\
Move Stapler Pad & 18 & \textbf{40} & 0 & 15 & 31 & 26 \\
Open Laptop & 68 & 88 & 0 & 65 & 85 & \textbf{98} \\
Open Microwave & \textbf{59} & 50 & 0 & 37 & 34 & 36 \\
Pick Diverse Bottles & 42 & 50 & 0 & 67 & 61 & \textbf{88} \\
Pick Dual Bottles & 57 & 56 & 1 & 84 & 68 & \textbf{96} \\
Place A2B Left & 49 & 72 & 0 & 65 & 53 & \textbf{78} \\
Place A2B Right & 39 & 68 & 1 & 58 & 54 & \textbf{88} \\
Place Bread Basket & 60 & 68 & 0 & 82 & 86 & \textbf{88} \\
Place Bread Skillet & 47 & 50 & 0 & 73 & 86 & \textbf{88} \\
Place Burger Fries & 86 & 86 & 0 & 95 & 95 & \textbf{96} \\
Place Can Basket & 10 & 22 & 0 & 51 & \textbf{69} & 15 \\
Place Cans Plasticbox & 73 & 18 & 0 & 93 & 96 & \textbf{100} \\
Place Container Plate & 72 & 94 & 0 & 80 & 85 & \textbf{98} \\
Place Dual Shoes & 45 & 72 & 0 & \textbf{74} & 51 & 72 \\
Place Empty Cup & 80 & 90 & 0 & 83 & 71 & \textbf{98} \\
Place Fan & 26 & 74 & 0 & 32 & 65 & \textbf{78} \\
Place Mouse Pad & 31 & 44 & 0 & 45 & 43 & \textbf{82} \\
Place Object Basket & 29 & 64 & 0 & 74 & \textbf{88} & 77 \\
Place Object Scale & 38 & 54 & 0 & 73 & 81 & \textbf{94} \\
Place Object Stand & 47 & 76 & 0 & 87 & 80 & \textbf{96} \\
Place Phone Stand & 37 & 52 & 0 & 46 & 43 & \textbf{90} \\
Place Shoe & 50 & 92 & 0 & 76 & 72 & \textbf{98} \\
Press Stapler & 63 & 74 & 3 & 71 & \textbf{94} & 92 \\
Put Bottles Dustbin & 50 & 54 & 0 & 80 & 27 & \textbf{84} \\
Put Object Cabinet & 22 & \textbf{82} & 0 & 28 & 38 & 78 \\
Rotate QRcode & 21 & 58 & 0 & 10 & 52 & \textbf{70} \\
Scan Object & 40 & 46 & 0 & 71 & 69 & \textbf{82} \\
Shake Bottle Horizontally & \textbf{100} & 92 & 9 & 91 & 99 & 98 \\
Shake Bottle & \textbf{100} & 98 & 10 & 85 & 98 & 98 \\
Stack Blocks Three & 25 & 78 & 0 & 96 & 51 & \textbf{100} \\
Stack Blocks Two & 43 & 92 & 0 & 97 & 89 & \textbf{98} \\
Stack Bowls Three & 52 & 64 & 0 & 72 & \textbf{80} & 73 \\
Stack Bowls Two & 70 & 74 & 0 & 91 & 91 & \textbf{94} \\
Stamp Seal & 21 & 54 & 0 & 37 & 55 & \textbf{90} \\
Turn Switch & 25 & 52 & 3 & 36 & \textbf{69} & 37 \\
\midrule
\textbf{Mean (50 tasks)} & 46.00 & 67.92 & 1.92 & 66.72 & 68.12 & \textbf{83.80} \\
\bottomrule
\end{tabular}
\end{lrbox}
\sbox{\robotwinwidthbox}{\resizebox{\linewidth}{!}{\usebox{\robotwintablebox}}}
\box\robotwincaptionbox
\nointerlineskip
\noindent
\ifdim\dimexpr\ht\robotwinwidthbox+\dp\robotwinwidthbox\relax>\robotwintableheight
    \resizebox*{!}{\robotwintableheight}{\usebox{\robotwintablebox}}%
\else
    \usebox{\robotwinwidthbox}%
\fi
\par
\end{table*}
\onecolumn
\begingroup
\makeatletter
\def\@captype{figure}
\makeatother

\newcommand{\VisualThoughtExample}[2]{%
  \begin{minipage}[t]{0.486\textwidth}
    \raggedright
    {\small\bfseries #2\par}%
    \vspace{1pt}%
    \makebox[\linewidth][c]{%
      \includegraphics[width=\linewidth,height=56pt,keepaspectratio]{src/visual_thought/#1.jpg}}%
  \end{minipage}%
}

\subsection{Visual Thought Gallery}
\label{app:visual_thought_gallery}

\noindent{\large\bfseries RoboDojo scenes\par}
\nobreak\smallskip

\noindent
\VisualThoughtExample{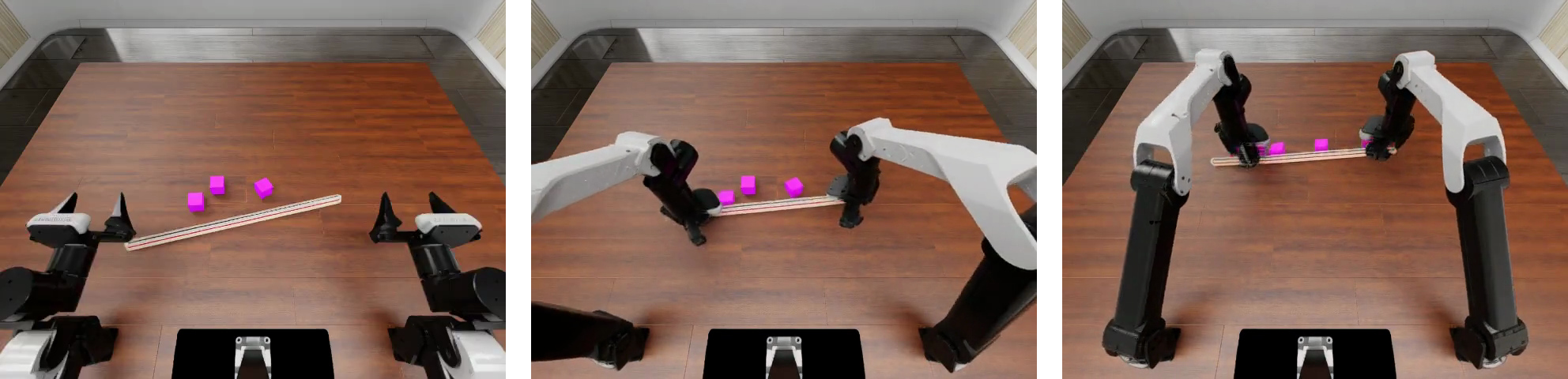}{Align Blocks}\hfill
\VisualThoughtExample{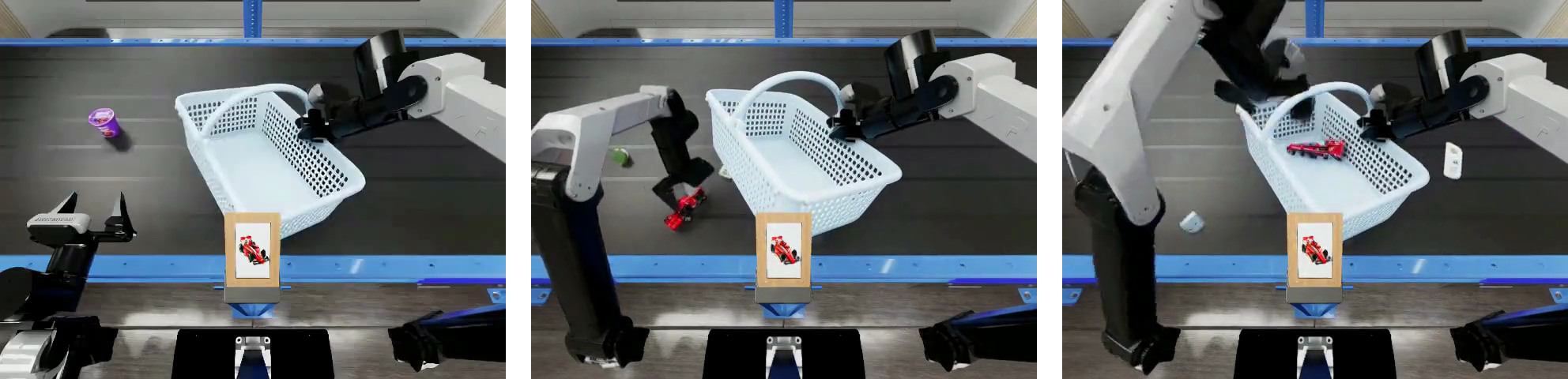}{Pick From Conveyor By Image}\par
\vspace{4pt plus 1fill}

\noindent
\VisualThoughtExample{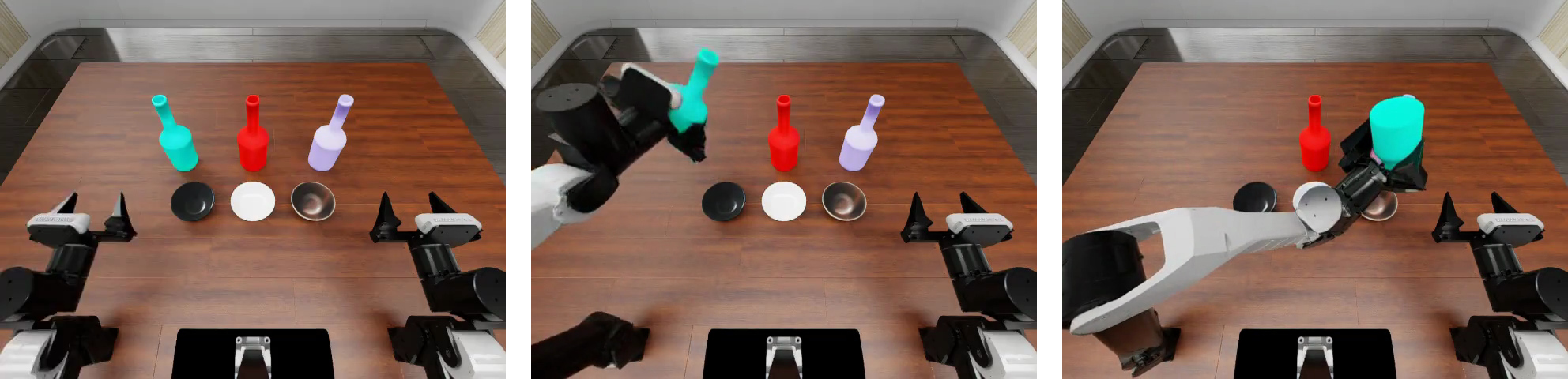}{Pour By Language}\hfill
\VisualThoughtExample{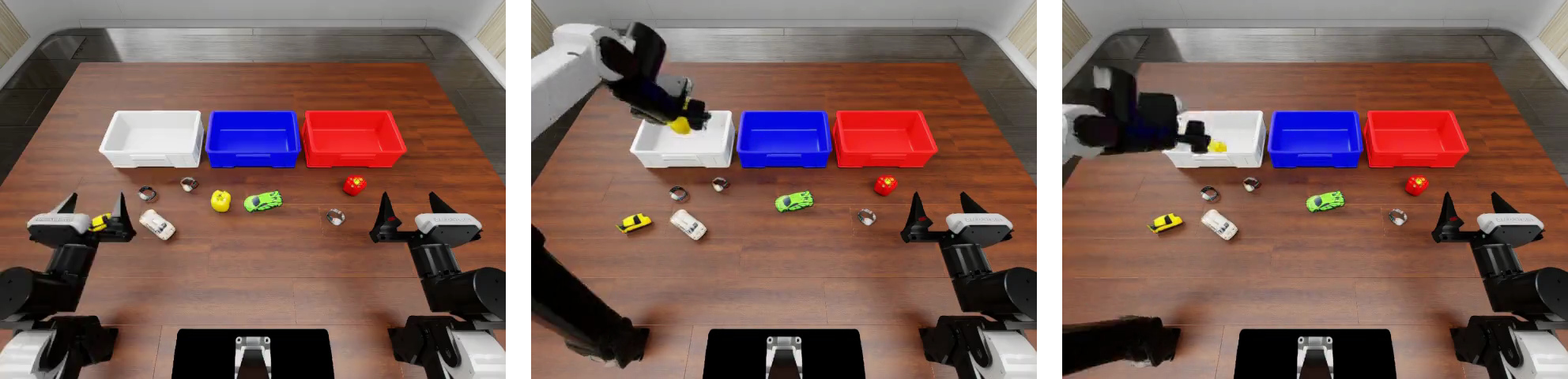}{Classify Objects By Language}\par
\vspace{4pt plus 1fill}

\noindent
\VisualThoughtExample{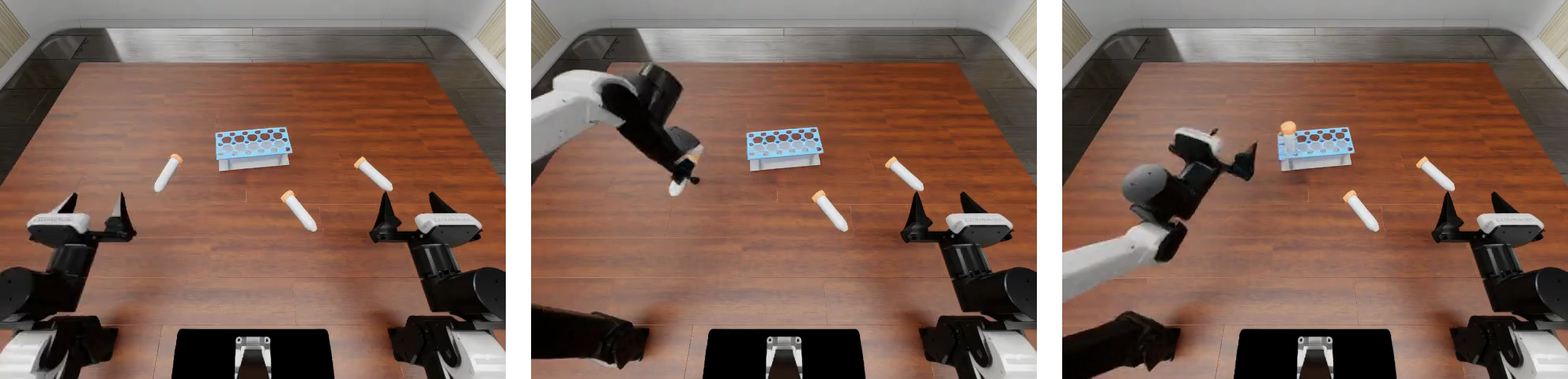}{Insert Tubes}\hfill
\VisualThoughtExample{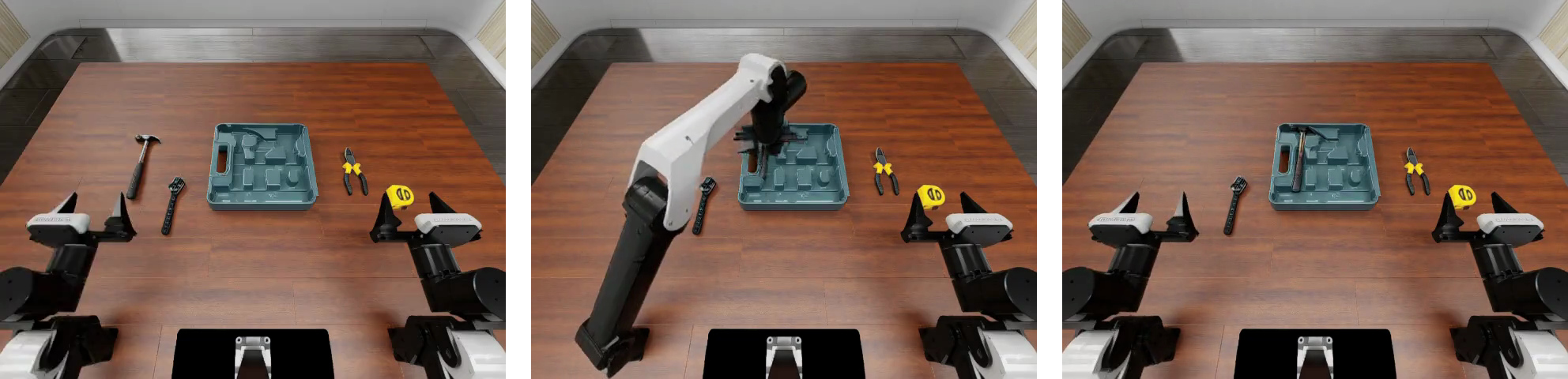}{Store Tools In Toolbox}\par
\vspace{4pt plus 1fill}

\noindent
\VisualThoughtExample{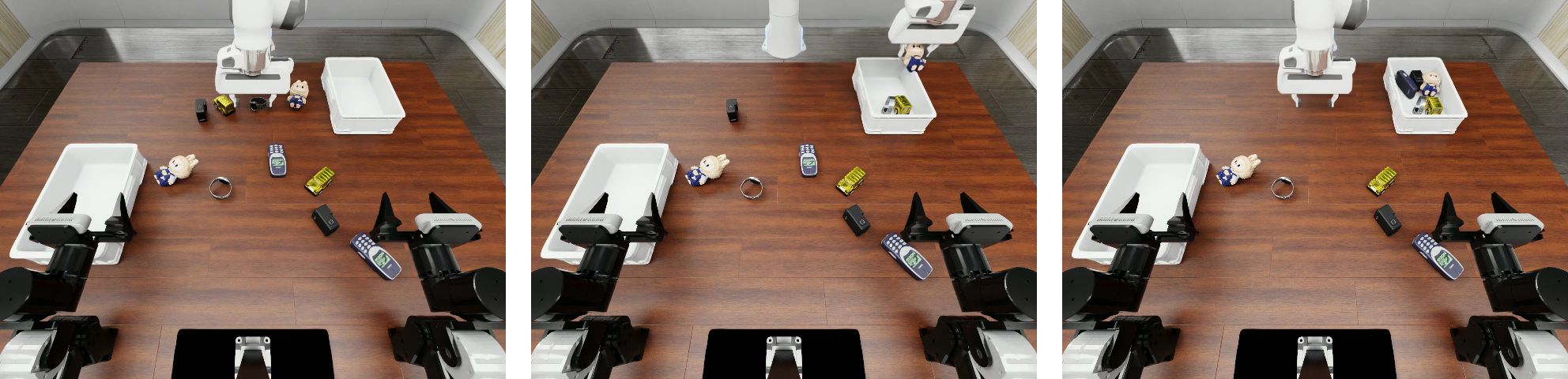}{Imitate Sorting Sequence}\hfill
\VisualThoughtExample{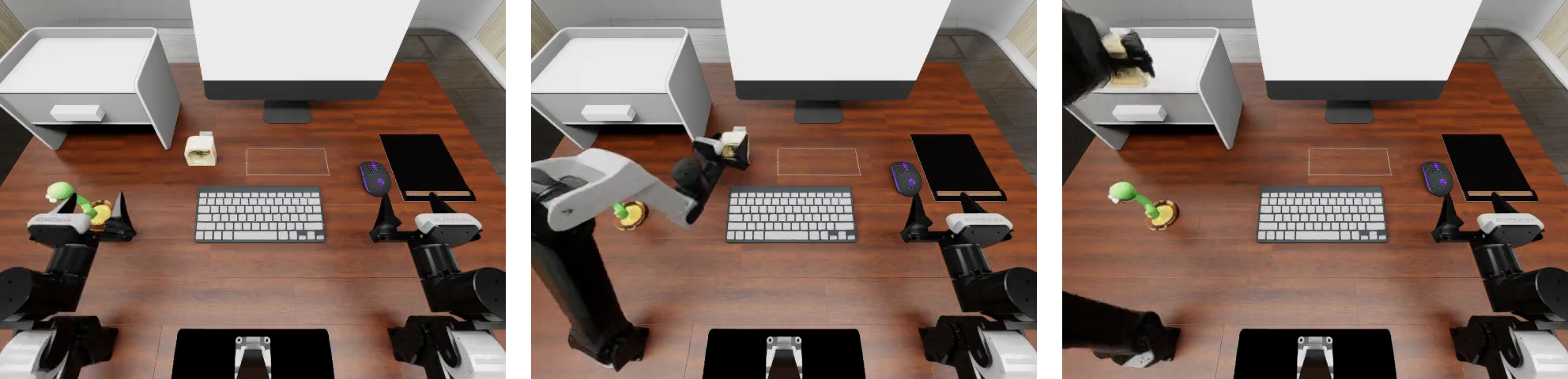}{Organize Table}\par
\vspace{4pt plus 1fill}

\noindent
\VisualThoughtExample{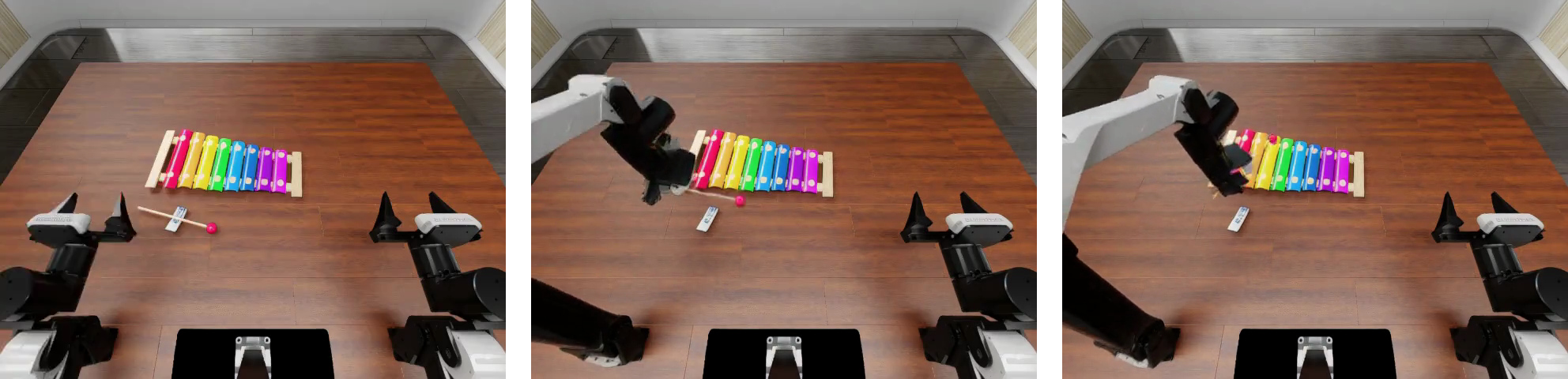}{Play Xylophone}\hfill
\VisualThoughtExample{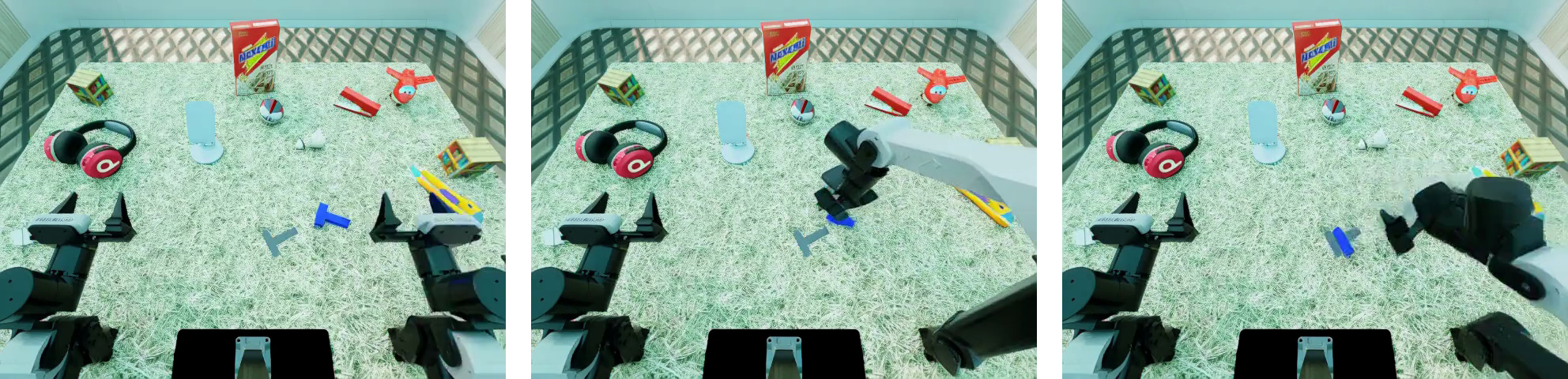}{Push T (randomized)}\par
\vspace{4pt plus 1fill}

\noindent
\VisualThoughtExample{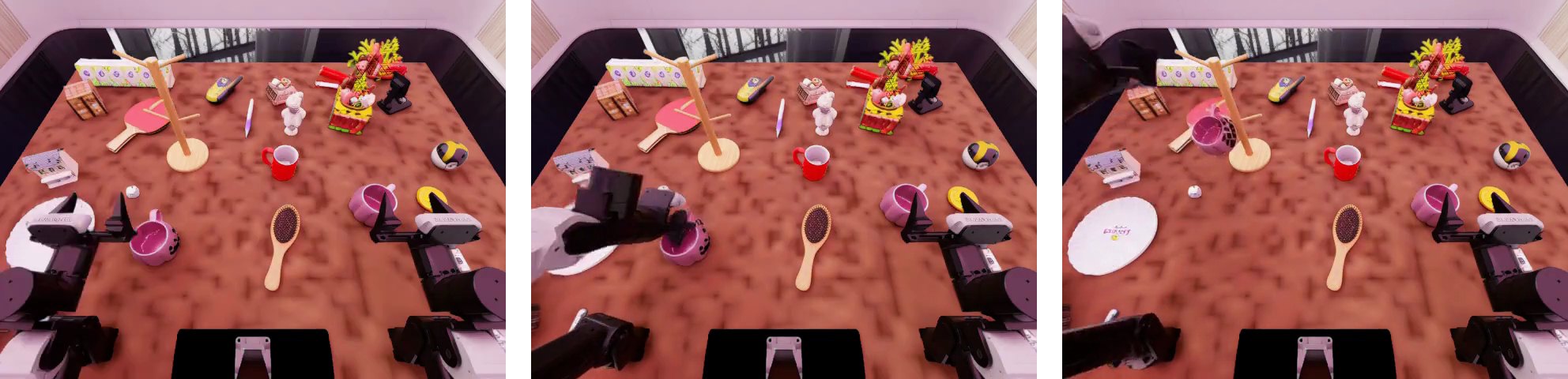}{Hang Mugs (randomized)}\hfill
\VisualThoughtExample{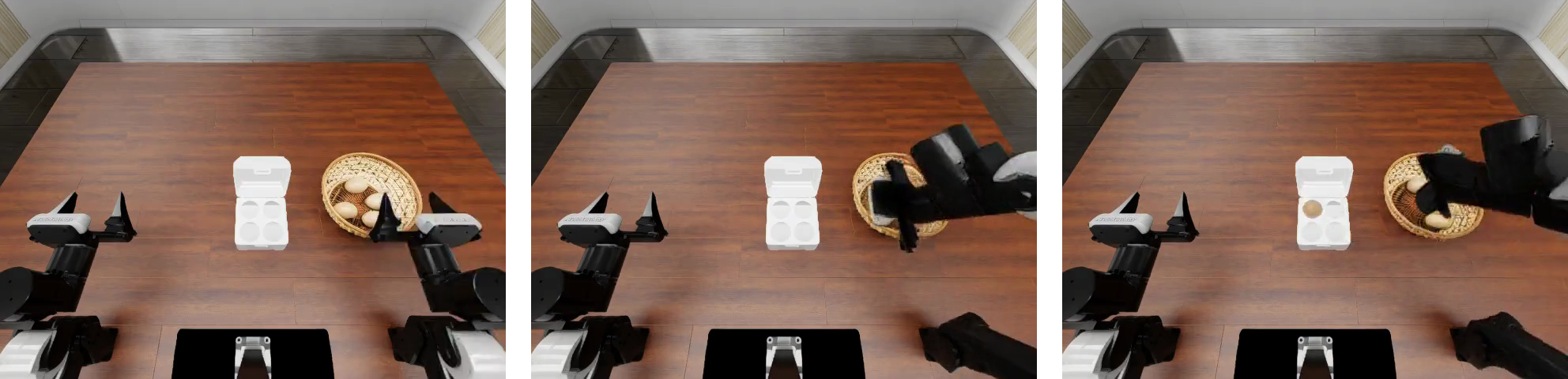}{Fill Egg Holder}\par
\vspace{4pt plus 1fill}

\noindent
\VisualThoughtExample{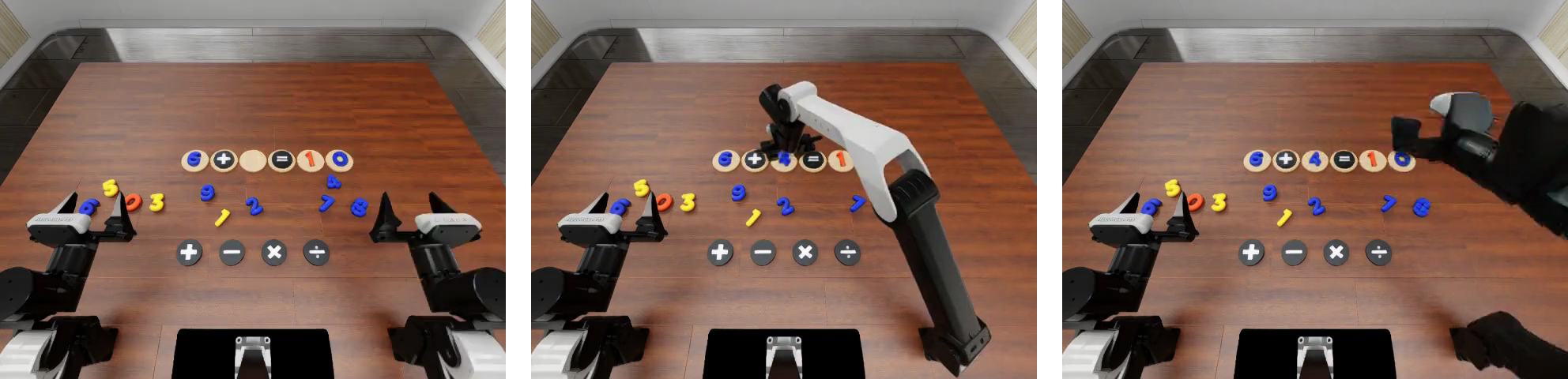}{Solve Equation}\hfill
\VisualThoughtExample{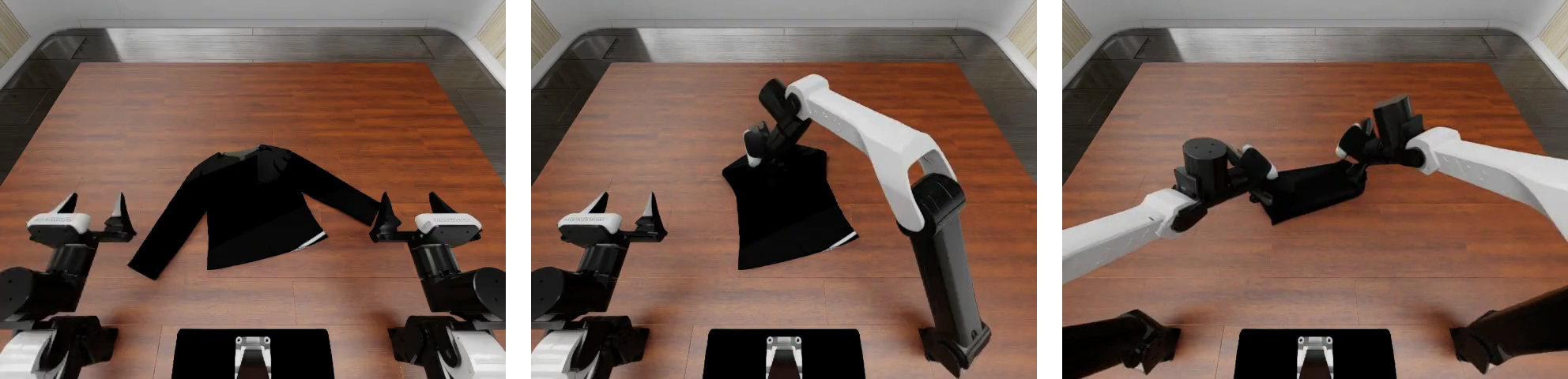}{Fold Clothes}\par
\vspace{4pt plus 1fill}

\noindent
\VisualThoughtExample{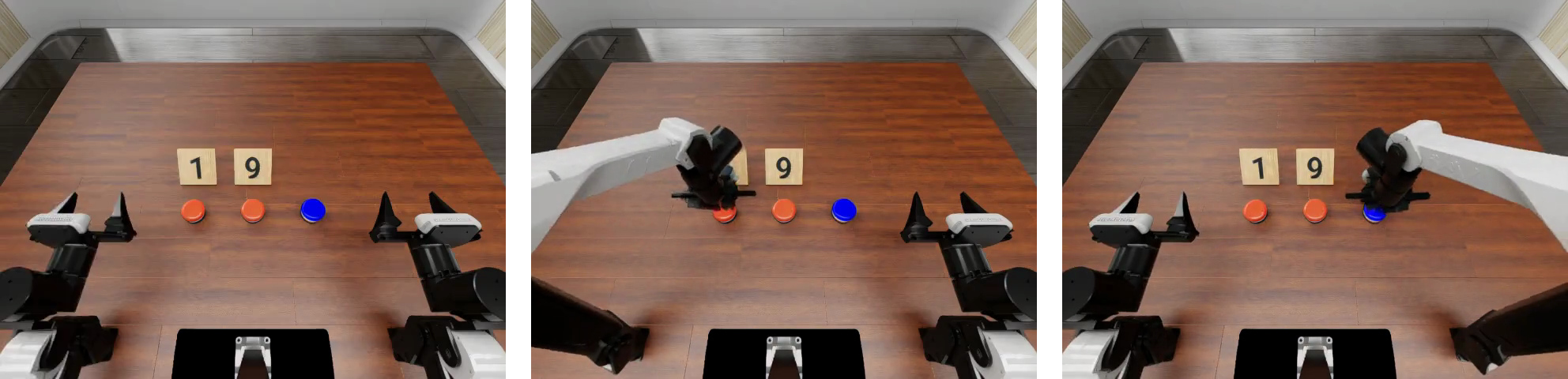}{Press By Number}\hfill
\VisualThoughtExample{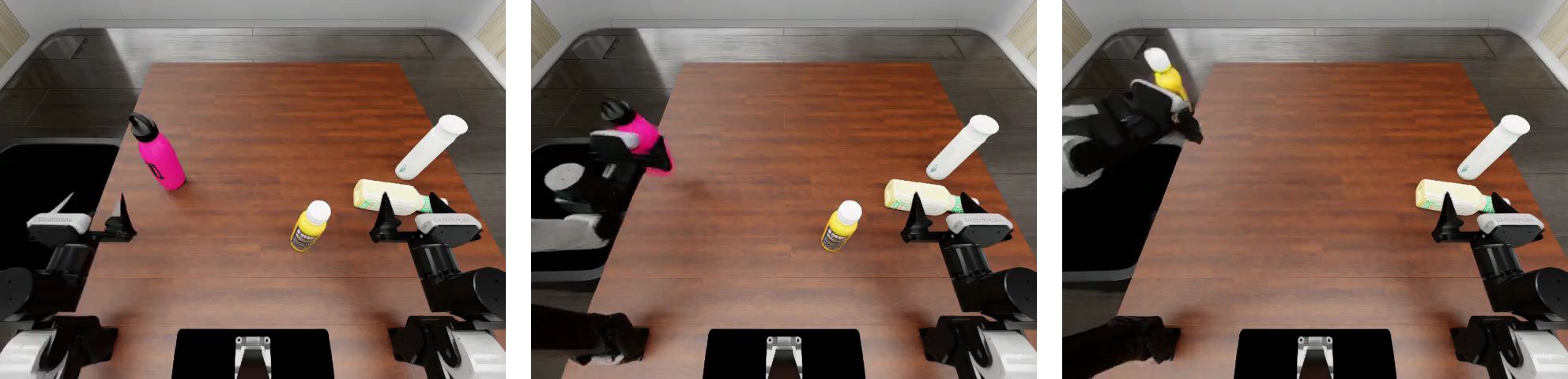}{Put Bottles Into Dustbin}\par
\vspace{4pt plus 1fill}

\noindent
\VisualThoughtExample{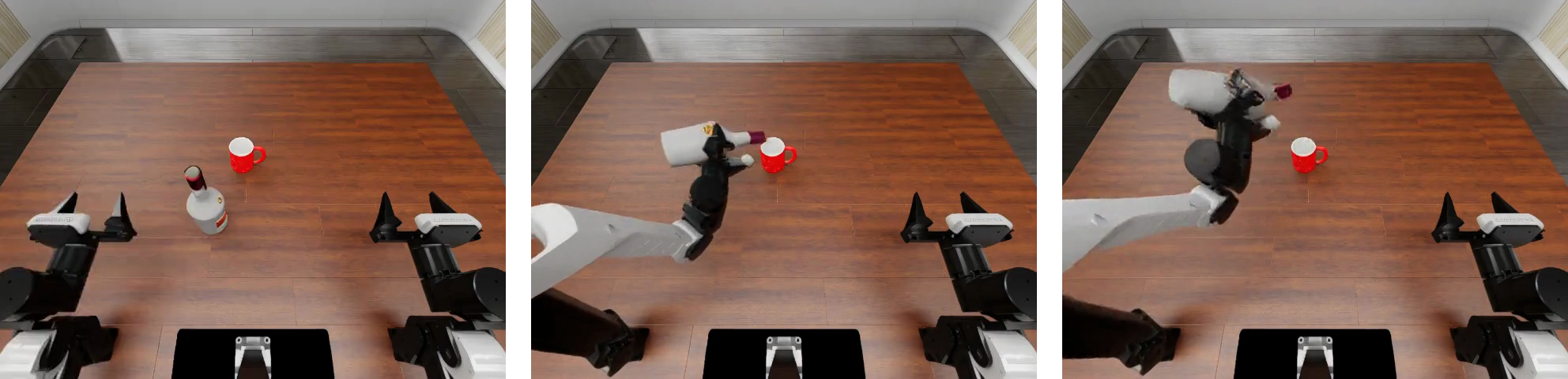}{Pour Liquid Into Cup}\hfill
\VisualThoughtExample{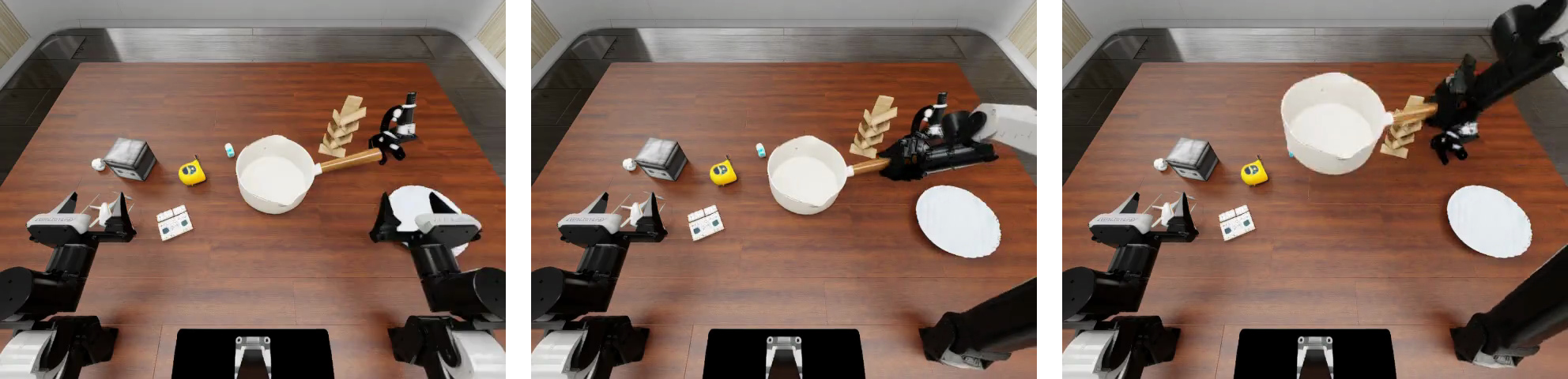}{General Pickup}\par

\caption{\textbf{Visual thought in RoboDojo.}
Each strip shows three chronological frames from a plan generated by the video expert. The randomized examples vary scene appearance and clutter. A plan can depict one interaction within a longer benchmark task.}
\label{fig:visual_thought_robodojo}
\newpage
\noindent{\large\bfseries Physical robot scenes\par}
\nobreak\smallskip

\noindent
\VisualThoughtExample{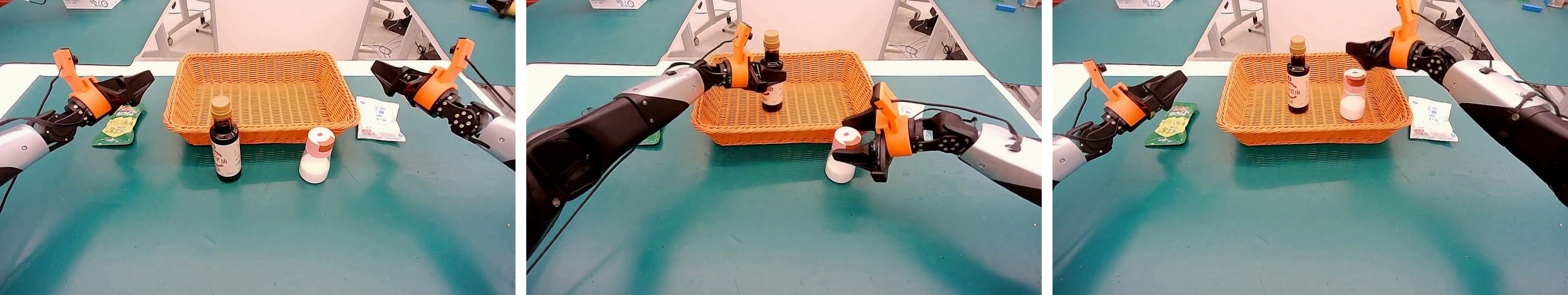}{Ordered bimanual packing}\hfill
\VisualThoughtExample{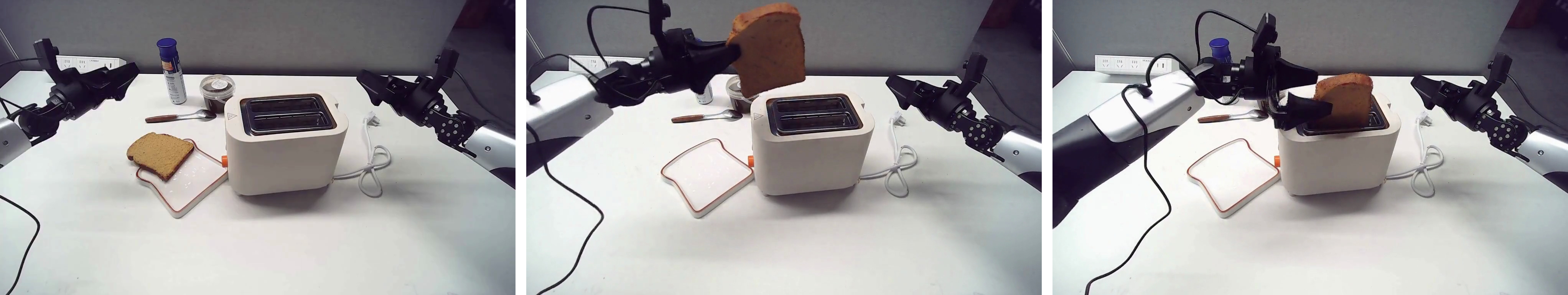}{Bread insertion}\par
\vspace{3pt plus 1fill}

\noindent
\VisualThoughtExample{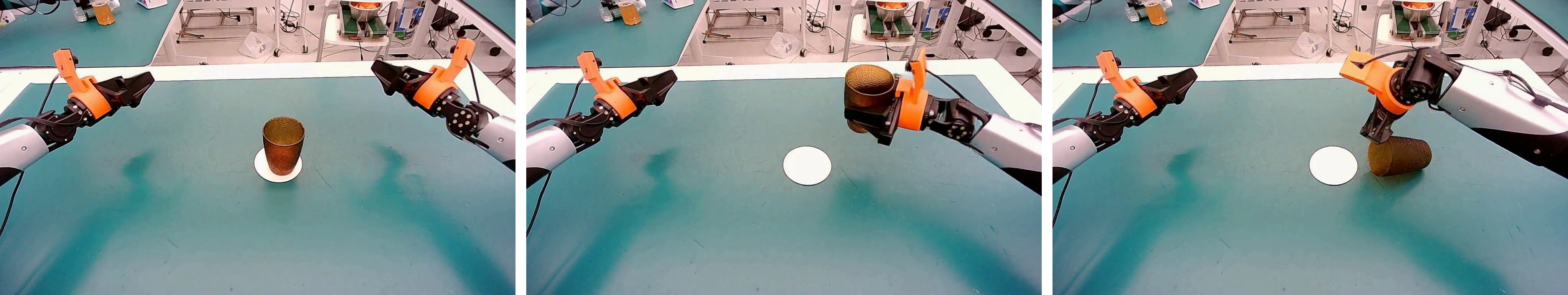}{Body grasp and sideways placement}\hfill
\VisualThoughtExample{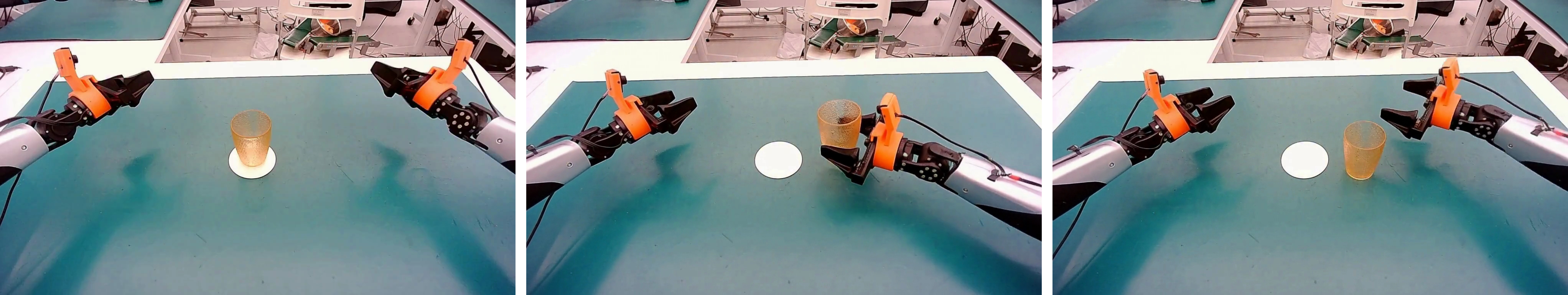}{Upright cup placement}\par
\vspace{3pt plus 1fill}

\noindent
\VisualThoughtExample{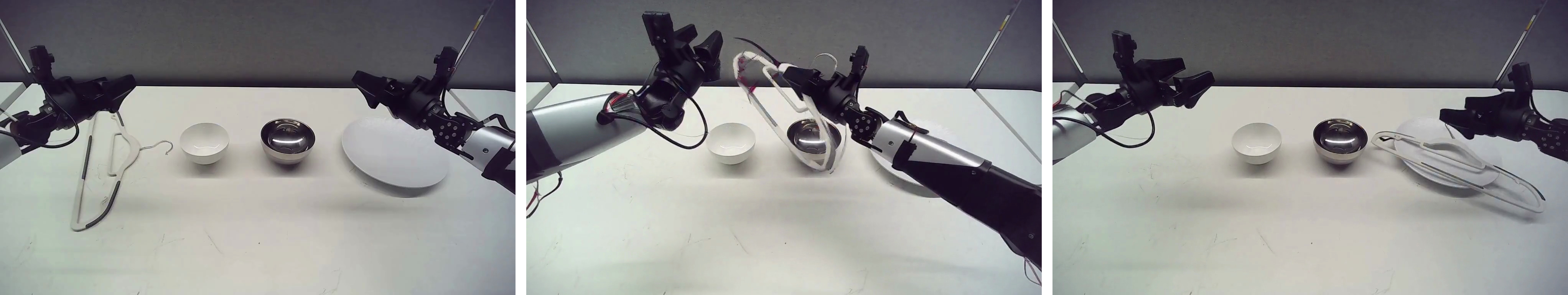}{Bimanual hanger transfer}\hfill
\VisualThoughtExample{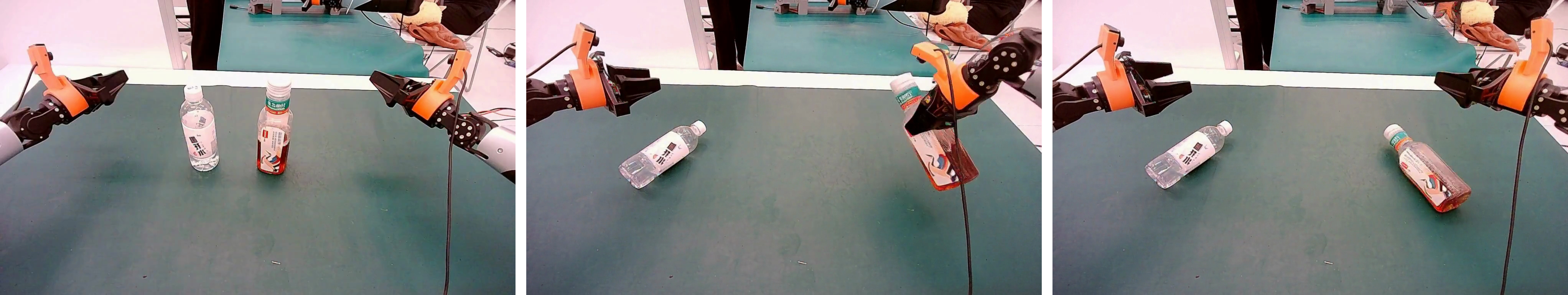}{Two-bottle reorientation}\par
\vspace{3pt plus 1fill}

\noindent
\VisualThoughtExample{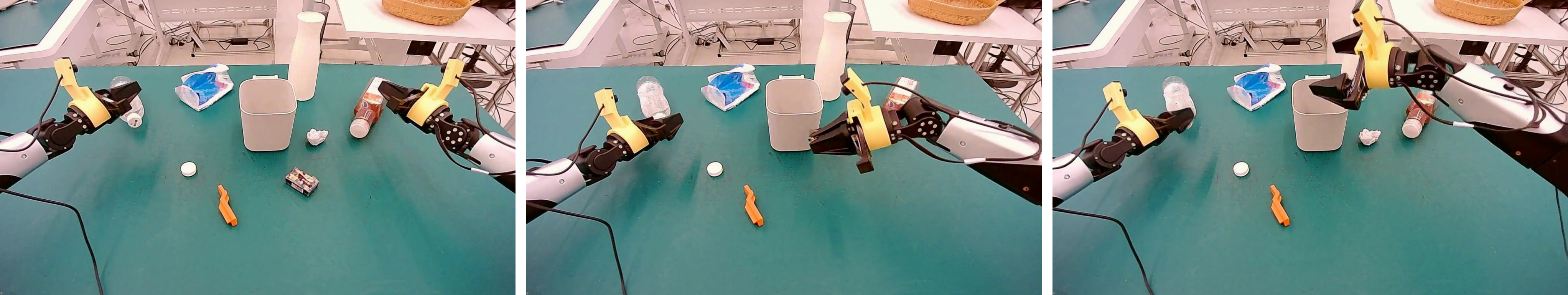}{Selective disposal}\hfill
\VisualThoughtExample{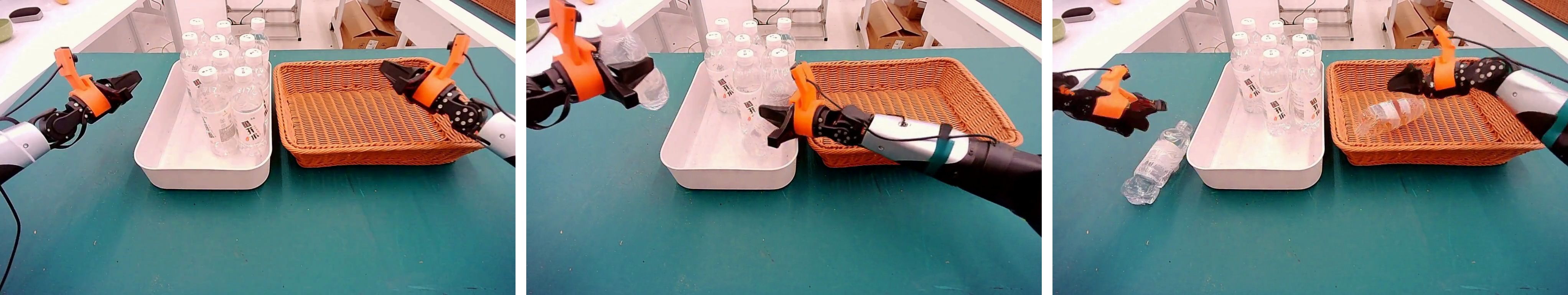}{Bimanual bottle transfer}\par
\vspace{3pt plus 1fill}

\noindent
\VisualThoughtExample{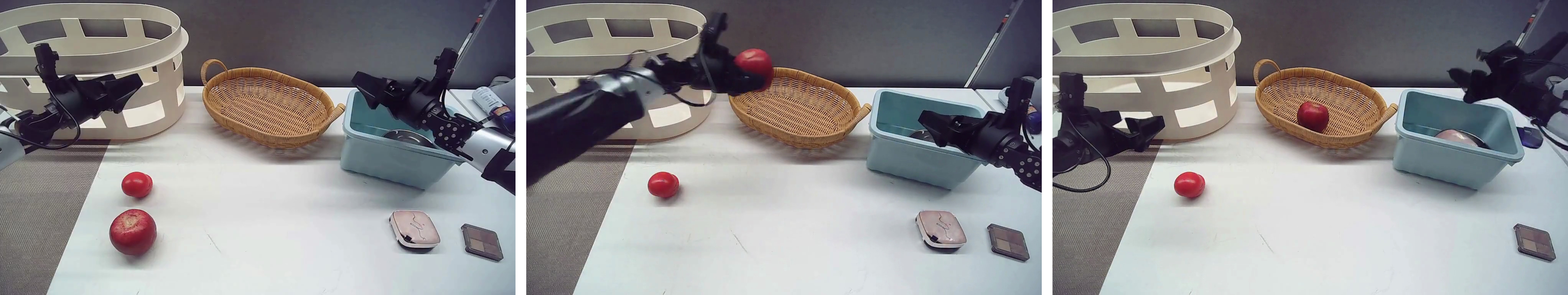}{Apple and compact sorting}\hfill
\VisualThoughtExample{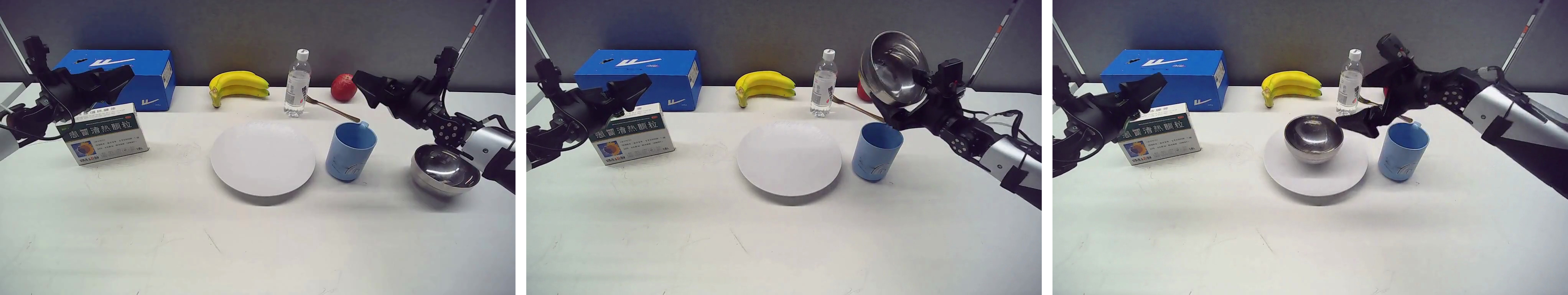}{Metal bowl onto a plate}\par
\vspace{3pt plus 1fill}

\noindent
\VisualThoughtExample{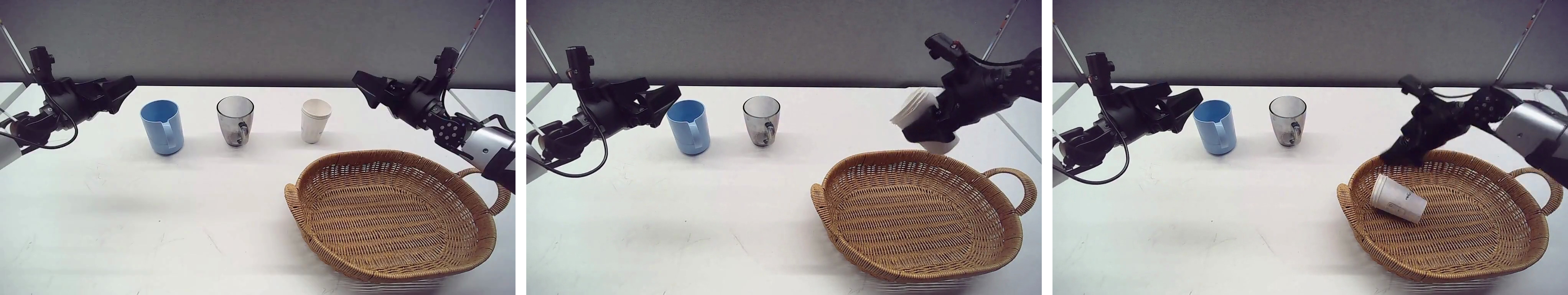}{Paper cup into a woven tray}\hfill
\VisualThoughtExample{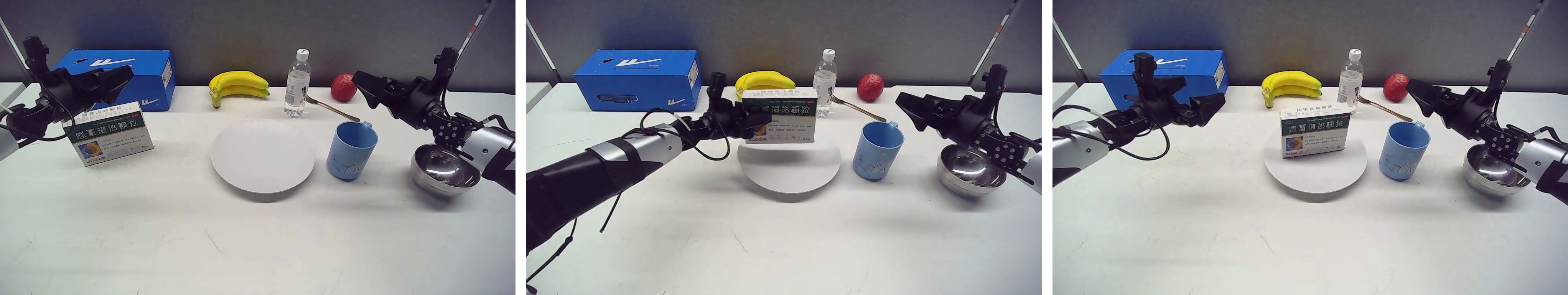}{Carton onto a plate}\par
\vspace{3pt plus 1fill}

\noindent
\VisualThoughtExample{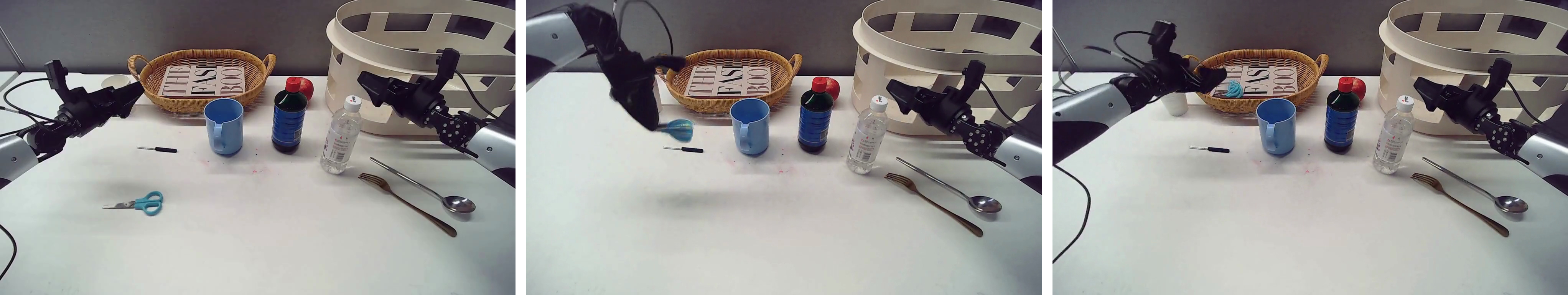}{Scissors into a woven tray}\hfill
\VisualThoughtExample{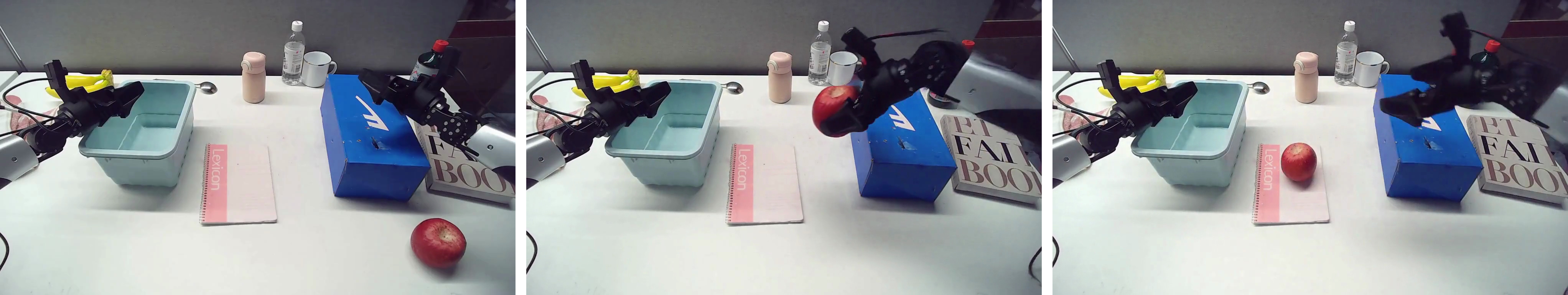}{Apple onto notebook}\par
\vspace{3pt plus 1fill}

\noindent
\VisualThoughtExample{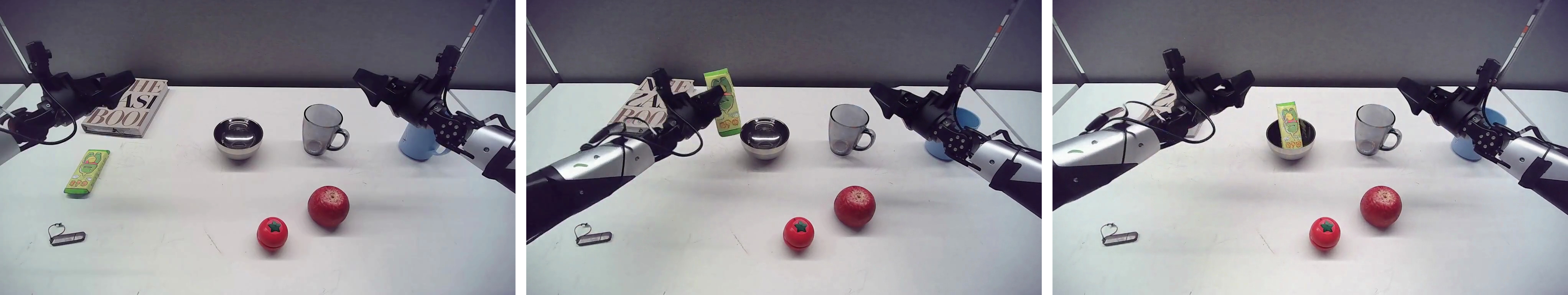}{Packet into a metal bowl}\hfill
\VisualThoughtExample{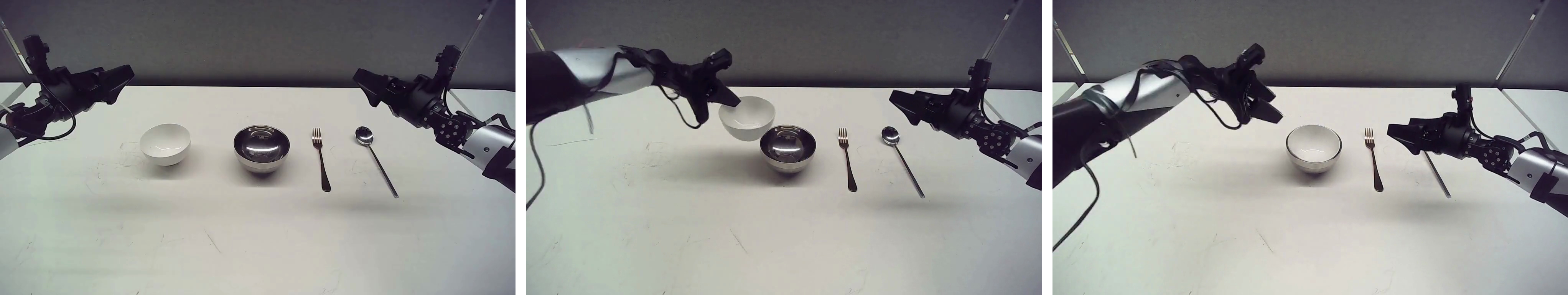}{Nesting two bowls}\par
\vspace{3pt plus 1fill}

\noindent
\VisualThoughtExample{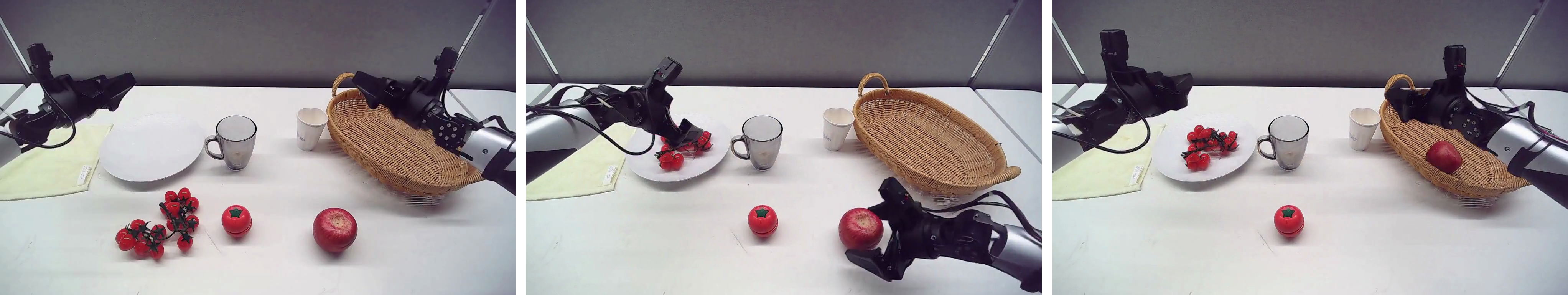}{Bimanual fruit sorting}\hfill
\VisualThoughtExample{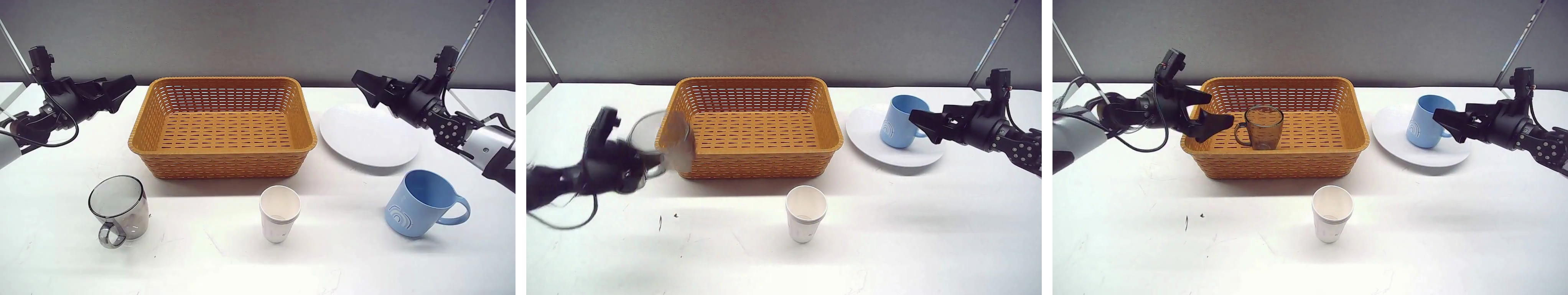}{Bimanual glass and mug placement}\par

\caption{\textbf{Visual thought in physical robot scenes.}
The video expert generates these plans from egocentric observations of real scenes. Each strip shows three chronological frames.}
\label{fig:visual_thought_real}
\endgroup

\end{document}